%% file: main.tex
\pdfoutput=1
\def\ARXIVMODE{1}
\documentclass{article}

\usepackage{microtype}
\usepackage{graphicx}
\usepackage{subcaption}
\usepackage{booktabs}
\usepackage{multirow}
\usepackage{colortbl}
\usepackage{xcolor}
\usepackage{hyperref}

\ifdefined\ARXIVMODE
  \usepackage[preprint]{icml2027}
  \makeatletter
  \renewcommand{\printAffiliationsAndNotice}[1]{\global\icml@noticeprintedtrue%
    \stepcounter{@affiliationcounter}%
    {\let\thefootnote\relax\footnotetext{\hspace*{-\footnotesep}%
      \textsuperscript{*}Corresponding author.
      Emails: \href{mailto:xli307@connect.hkust-gz.edu.cn}{\textcolor{BestBlue}{xli307@connect.hkust-gz.edu.cn}},
      \href{mailto:leizhu@hkust-gz.edu.cn}{\textcolor{BestBlue}{leizhu@hkust-gz.edu.cn}}.
      \textit{Preprint.}%
    }}%
  }
  \makeatother
\else
  \usepackage{icml2027}
\fi

\usepackage{amsmath}
\usepackage{amssymb}
\usepackage{mathtools}
\usepackage{amsthm}
\usepackage[capitalize,noabbrev]{cleveref}

\definecolor{RowTint}{HTML}{F0F6FC}
\definecolor{BestBlue}{HTML}{0072B5}

\icmltitlerunning{World Models for Visual Fusion: Persistent Scene Estimation under Sensor Degradation}

\begin{document}

\twocolumn[
\icmltitle{World Models for Visual Fusion: \texorpdfstring{\\}{ } Persistent Scene Estimation under Sensor Degradation}

\icmlsetsymbol{corr}{*}

\ifdefined\ARXIVMODE
\begin{icmlauthorlist}
{\normalsize\bfseries Xilai Li\qquad Lei Zhu\textsuperscript{*}}
\par\vspace{3.5pt}
{\normalsize\normalfont The Hong Kong University of Science and Technology (Guangzhou), Guangzhou, China}
\par\vspace{3pt}
{\small\normalfont\textbf{Project Page:}\ \href{https://ixilai.github.io/OmniSpec-World/}{\textcolor{BestBlue}{https://ixilai.github.io/OmniSpec-World}}}
\end{icmlauthorlist}
\hypersetup{pdfauthor={Xilai Li, Lei Zhu}}
\else
\begin{icmlauthorlist}
\icmlauthor{Anonymous Authors}{anon}
\end{icmlauthorlist}

\icmlaffiliation{anon}{Anonymous Institution}
\icmlcorrespondingauthor{Anonymous Author}{anonymous@example.org}
\fi

\icmlkeywords{World Models for Visual Fusion, Persistent Scene Estimation, Sensor Degradation, Causal Video Diffusion, All-Weather Restoration, Infrared-Visible Fusion, ICML}

\ifdefined\ARXIVMODE
\vskip 0.14in
{\centering
  {\includegraphics[width=1.00\textwidth]{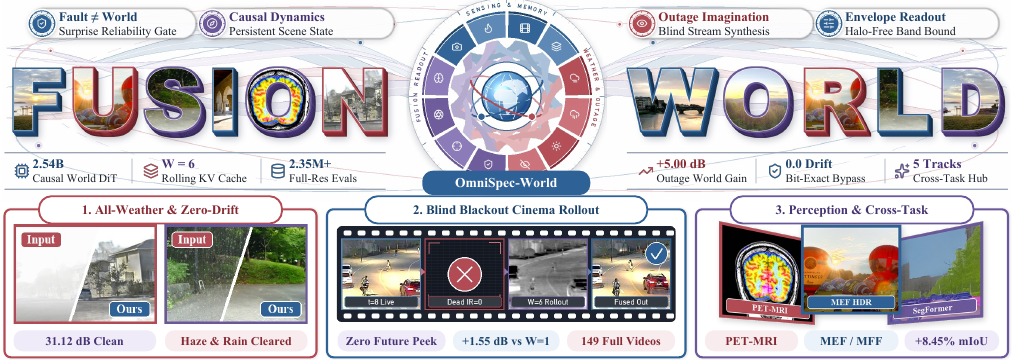}}\par
  \captionof{figure}{Overview of \textbf{OmniSpec-World}, a 2.54B-parameter causal scene world model for visual fusion. Top: zero-phase clean bypass, six-block causal memory, and world rollout around a multispectral hub. Bottom: daytime adverse-weather restoration, blind blackout cinema rollout, and cross-task perception transfer.}
  \label{fig:hero_cover}
}
\vskip 0.14in
\else
\vskip 0.3in
\fi
]

\ifdefined\ARXIVMODE
\printAffiliationsAndNotice{\textsuperscript{*}Corresponding author. }
\else
\printAffiliationsAndNotice{}
\fi

\input{sections/abstract}
\input{sections/intro}
\input{sections/related}
\input{sections/method}
\input{sections/experiments}
\input{sections/conclusion}

\ifdefined\ARXIVMODE\else\clearpage\fi
\input{sections/statements}

\bibliography{refs}
\bibliographystyle{icml2027}

\newpage
\appendix
\onecolumn
\input{sections/appendix}

\end{document}

%% file: sections/abstract.tex
\begin{abstract}
Visual fusion seeks to recover a coherent physical scene from complementary sensors for dependable open-world perception. Existing methods fuse raw observations directly, causing dynamic degradations and multi-frame blackouts to entangle transient sensor faults with scene structure. Because physical scenes evolve under continuous causal dynamics while corruptions fluctuate locally, modeling the underlying world state offers a natural way to decouple reliability from scene representation. From this perspective, we present \textbf{OmniSpec-World}, a visual fusion world model that reframes registered image and video fusion as persistent causal scene estimation. A 2.54B-parameter 3D block-causal world model pairs Continuous Noise-Bridged Diffusion Forcing (CN-BDF) with six-block latent memory, mapping per-sensor reliability into adaptive noise phases to track scene dynamics across videos and stills while predicting missing modalities across blind outages without future frames. Guided by this world state, a modality-asymmetric zero-phase cascade passes clean streams through an exact bypass and restores degraded streams by clearing local interference before global scattering and illumination recovery, followed by signed band-bounded detail readout within source envelopes. Across clean stills, compound corruptions, full-length videos, sensor blackouts, and downstream perception, one unified checkpoint delivers strong fidelity, outage recovery, and semantic utility, while its frozen world encoder with lightweight readouts transfers across multi-focus, multi-exposure, and medical imaging.
\end{abstract}

%% file: sections/intro.tex
\section{Introduction}\label{sec:intro}

A thermal camera reveals a pedestrian stepping into an unlit crosswalk, while a visible camera captures the curb geometry and lane markings that anchor that pedestrian on the road. Combining these complementary spectra is foundational to autonomous driving, nighttime robotics, and aerial search-and-rescue, where any single sensor loses critical evidence under darkness, haze, rain, or glare~\citep{ma2019survey,zhang2021survey}. Beyond visual legibility for human operators, unified visual fusion supplies downstream detectors, segmenters, and trackers with stable spatial geometry and semantic contrast across changing environments~\citep{liu2024timfusion,tang2025c2rf,cheng2025fusionbooster,wu2025sage,liu2026evofuse}. Preserving faithful physical structure across clean, degraded, and partially blinded sensing regimes is essential for reliable embodied perception.

Recent visual fusion research has advanced along three main threads. Spatial image fusion frameworks learn equivariant representations, source-guided attention, and dual-prior distillation to combine fine visible textures with thermal saliency on clean static pairs~\citep{zhao2024emma,wang2025siba,shi2026p2fusion}. Degradation-aware pipelines extend fusion toward adverse environments via language prompts, weather-specific restoration modules, or coupled generative diffusion~\citep{yi2024textif,zhang2025omnifuse,li2026awfusion,li2026amgfuse,zhang2026recofuse}. In parallel, video fusion moves beyond framewise processing through neighboring-frame alignment and streaming diffusion to encourage temporal smoothness across dynamic sequences~\citep{gong2025temcoco,zhao2025univf,tang2026videofusion,liu2026sdmfusion}.

\begin{figure*}[t]
  \centering
  \includegraphics[width=\ifdefined\ARXIVMODE 0.985\textwidth\else 0.92\textwidth\fi]{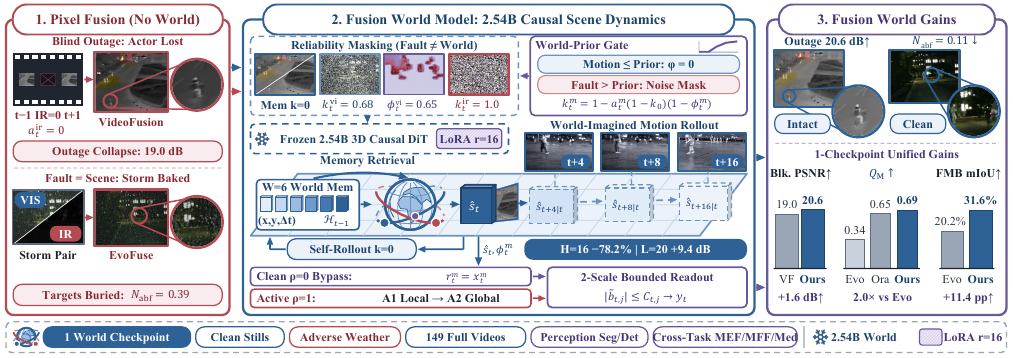}
  \caption{World-modeling paradigm of \textbf{OmniSpec-World}. Left: direct pixel blending loses targets during Track~D thermal blackouts (\(19.0\) vs.\ \(20.6\)\,dB) and bakes storm particles. Center: 2.54B causal world model for persistent scene estimation with CN-BDF phases and \(W{=}6\) rollout. Right: unified and cross-task gains.}
  \label{fig:teaser}
\end{figure*}

Beneath steady progress within individual regimes, existing designs share one assumption: fusion is cast as direct appearance blending of current observations (\cref{fig:teaser}, left). Roadways and moving actors belong to the persistent environment, whereas rain streaks, infrared stripes, shutter blackouts, and automatic gain control (AGC) drift belong to transient sensing. Blending raw appearance without a causal model of scene dynamics lets corruption masquerade as physical structure, creating three fundamental bottlenecks: symmetric restoration perturbs clean companion streams under asymmetric noise, momentary camera outages and gain flicker disrupt short-window video pipelines, and unconstrained detail sharpening produces synthetic halo overshoot across high-contrast edges.

To break this entanglement, we observe that physical scene structure and object motion evolve coherently under temporally causal dynamics, whereas sensor faults fluctuate locally across modalities and frames (\cref{fig:teaser}, center). Visual fusion should therefore move beyond pixel mixing and adopt a \emph{world-model paradigm} for reliability-conditioned persistent scene estimation and missing-modality imagination. Anchoring perception to a generative multispectral world prior that tracks persistent latent dynamics and quantifies per-sensor reliability sustains object structure across multi-frame outages, leaves clean streams intact via exact restoration bypass, and transfers detail within source envelopes.

Building on this principle, we introduce \textbf{OmniSpec-World}\ifdefined\ARXIVMODE\ (\cref{fig:hero_cover})\fi, a world model for visual fusion unifying clean stills, adverse weather and degradation, continuous video, outages, and cross-task imaging through one causal chain: estimate, restore, and render. A 2.54B-parameter 3D block-causal world model conditioned via Continuous Noise-Bridged Diffusion Forcing (CN-BDF) maintains a six-block latent memory of scene dynamics, treating still pairs as the zero-history case. Guided by this world state, an asymmetric zero-phase cascade routes clean streams through a bit-exact bypass and clears local artifacts before scattering recovery, after which a signed band-bounded readout renders crisp two-scale detail within source envelopes (\cref{fig:teaser}, right). Our main contributions are:

\begin{itemize}
\item We introduce OmniSpec-World, bringing world models to visual image and video fusion via persistent causal scene estimation that decouples scene dynamics from volatile sensor degradation.
\item We formulate Continuous Noise-Bridged Diffusion Forcing (CN-BDF), pairing a closed-form surrogate-risk reliability phase law with six-block causal memory to predict missing modalities during outages.
\item We design a world-guided asymmetric zero-phase cascade and signed band-bounded readout that route clean streams via bit-exact bypass and constrain two-scale detail within source envelopes.
\item We demonstrate unified VIS-IR checkpoint leadership across clean stills, compound corruptions, 149 full-length videos, blind outages, and perception, plus frozen-world readout transfer across fusion tasks.
\end{itemize}

%% file: sections/related.tex
\section{Related Work}\label{sec:related}

\begin{figure*}[t]
  \centering
  \includegraphics[width=\ifdefined\ARXIVMODE 0.935\textwidth\else 1.00\textwidth\fi]{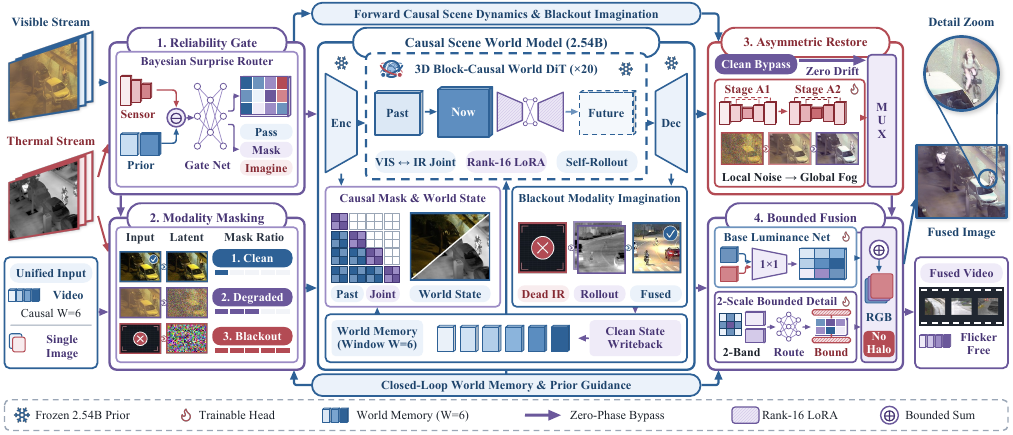}
  \caption{Closed-loop architecture of \textbf{OmniSpec-World}. Left: (1)~Reliability Gate and (2)~Modality Masking weight clean, degraded, or blackout latents against world priors. Center: 2.54B Causal Scene World Model runs 3D DiT persistent estimation, blackout imagination, and \(W{=}6\) memory feedback. Right: (3)~Asymmetric Restore and (4)~Bounded Fusion render halo-free RGB.}
  \label{fig:overview}
\end{figure*}

\subsection{Visual Image Fusion}

Spatial image fusion integrates visible and thermal cues via learned features. Decomposition designs separate shared and specific cues via correlation losses, equivariant priors, or high-order coupling~\citep{zhao2023cddfuse,zhao2024emma,zheng2024ship}. Attention models localize salient regions via source weighting, pixel distributions, or intervention-stable learning~\citep{wang2025siba,xia2026regionfuse,wang2026cfi}, while registration networks align views jointly~\citep{li2025mulfscap,tang2025c2rf}. Semantic pipelines inject segmentation masks, foundation priors, dual distillation, or evolutionary boosting~\citep{zhang2024mrfs,wu2025sage,shi2026p2fusion,liu2024timfusion,cheng2025fusionbooster,liu2026evofuse}. Because shared spatial responses govern both salience and artifact transmission, degraded inputs entangle physical object edges with volatile sensor noise across static pairs. OmniSpec-World decouples modality reliability first via a persistent causal world state and transfers source-bounded complementary detail cleanly from selectively restored streams.

\subsection{Degradation-Aware and Unified Cross-Task Fusion}

Robust fusion tackles adverse conditions and diverse modalities via explicit conditioning or shared backbones. Prompt-guided models steer selection and diffusion with language control~\citep{yi2024textif,zhang2024textdifuse,zhang2025omnifuse}, while unified networks transfer pretrained representations across corruptions~\citep{tang2025controlfusion,li2025umcfuse,li2026upfusion}. Weather pipelines restore visibility or couple reverse diffusion with fusion~\citep{li2026amgfuse,li2026awfusion}, and resilient designs suppress structured perturbations~\citep{zhang2026recofuse,li2025a2rnet}. Across broader tasks, unified transformers and exposure specialists model dynamic range via task interaction or lookup tables~\citep{ma2022swinfusion,cheng2025gifnet,jiang2023meflut}, while multi-focus and medical networks target depth sharpness or anatomical synthesis~\citep{zhang2024dbmfif,xie2025stackmff,li2023gesenet,tang2022matr}. Prompt routing and framewise restoration act without a zero-phase gate or temporal memory, perturbing clean companion streams. OmniSpec-World keeps clean sensors intact and anchors restoration to causal world scene estimates.

\subsection{Video Fusion and Causal World Models}

Video fusion and generative world models capture temporal structure from distinct viewpoints. Windowed video fusion stabilizes dynamic scenes via semantic collaboration and frame alignment~\citep{gong2025temcoco,zhao2025univf,tang2026videofusion}. Streaming diffusion and history-conditioned motion guidance improve sequential efficiency and drift resilience across observed sequences, as in SDMFusion and DRFusion~\citep{liu2026sdmfusion,li2026drfusion,li2026mavfusion}, while unregistered and low-light video networks enforce spatio-temporal consistency~\citep{ding2026cmvf,zhao2026uscfnet}. In sequence generation, Diffusion Forcing assigns per-frame noise levels for causal rollouts and distillation~\citep{chen2024diffusionforcing,song2025dfot,yin2025causvid}. Interactive, driving, and clinical world models predict action-conditioned physical or biological state transitions~\citep{bruce2024genie,wu2024ivideogpt,gao2024vista,yang2025mewm}, rollout memory sustains long-horizon coherence~\citep{alonso2024diamond,huang2025selfforcing,xiao2025worldmem}, and large 3D video backbones encode broad physical priors~\citep{wan2025,agarwal2025cosmos}. Recent map-grounded simulators anchor open-ended RGB generation to retrieved static street views~\citep{seo2026seoulwm}. Existing history-guided video fusion such as DRFusion suppresses drift across intact streams without reliability-gated missing-modality prediction during outages, whereas Diffusion Forcing and prior world models schedule noise without coupling corruption energy to prior uncertainty. OmniSpec-World bridges live sensors to a 3D causal world state via CN-BDF phases, sustaining multispectral scene structure across blind outages.

%% file: sections/method.tex
\section{Methodology}\label{sec:method}

\paragraph{Causal Chain and Problem Formulation.}
At step \(t\), we observe a registered visible RGB and long-wave infrared pair \(x_t=(x_t^{\mathrm{vi}},x_t^{\mathrm{ir}})\) in \([0,1]\) with availability indicators \(a_t^m\in\{0,1\}\) for \(m\in\{\mathrm{vi},\mathrm{ir}\}\). Here \emph{causal} denotes strict temporal causality, estimating latent scene state \(\hat{s}_t\) solely from observations up to step \(t\) with zero future frames. As shown in \cref{fig:overview}, OmniSpec-World forms one closed-loop causal pipeline organized symmetrically around a central 2.54B-parameter Causal Scene World Model: upstream Bayesian surprise routing (Module~1) and adaptive modality masking (Module~2) compare sensor cues against feedback world priors to weight clean, degraded, and blackout latents so the world model infers \(\hat{s}_t\), imagines missing modalities, and updates its \(W{=}6\) memory bank; downstream asymmetric restoration (Module~3) routes clean sensors via a zero-drift bypass while restoring degraded streams in physical order to \(r_t^m\); and bounded fusion (Module~4) pairs base luminance mixing with two-scale source-bounded detail synthesis to render halo-free RGB and flicker-free video. Together, \(\hat{s}_t\) and \(\phi_t^m\) decouple scene motion from sensor faults, ordered restoration prevents noise amplification, and envelope clamping prevents halo overshoot.

\subsection{Causal Multi-Spectral World State via CN-BDF}

A multi-spectral world estimator must separate persistent dynamics from volatile corruption. In the Bayesian surprise router (Module~1), let \(\delta_t^m\) denote corruption energy and \(v_t^m\) denote world-prior uncertainty on a normalized Wan2.2-VAE latent scale (\cref{app:details}). At \(t{=}0\), prior \(\pi_0\) projects any live companion stream via a ridge-calibrated cross-modal bridge while \(v_0^m\) sums bridge residual variance and companion corruption energy; for \(t{\ge}1\), \(\pi_t\) assimilates the live bridge into \(\hat{s}_{t-1}\) while temporal innovations update \(v_t^m\). Continuous Noise-Bridged Diffusion Forcing (CN-BDF) maps excess corruption \(e_t^m=\max(2\delta_t^m-v_t^m,0)\) to a continuous reliability phase:
\begin{equation}
  \phi_t^m = \frac{e_t^m}{1+e_t^m}.
  \label{eq:cnbdf-phase}
\end{equation}
This rational law minimizes a local Gaussian surrogate observation risk (\cref{app:details}): \(\phi_t^m\) vanishes identically whenever \(2\delta_t^m\le v_t^m\) to pass clean sensors intact, and approaches unity smoothly under heavy corruption. Modality masking (Module~2) extends Diffusion Forcing schedules~\citep{chen2024diffusionforcing,song2025dfot} with reliability and availability \(a_t^m\) above noise floor \(k_0\in[0,1)\):
\begin{equation}
  k_t^m = 1-a_t^m(1-k_0)(1-\phi_t^m).
  \label{eq:cnbdf-noise}
\end{equation}
Encoded tokens \(z_t^m\) form variance-preserving inputs \(u_t^m=\sqrt{1-k_t^m}\,a_t^m z_t^m+\sqrt{k_t^m}\,\xi_t^m\) with standard Gaussian \(\xi_t^m\), spanning clean latents, partially masked degraded latents, and pure Gaussian blackout tokens (\(a_t^m{=}0 \Rightarrow k_t^m{=}1\)) for missing-modality imagination.

\input{tables/tab1_omnideg}

We initialize the 2.54B-parameter 3D block-causal backbone from the 20-block prefix of Wan2.2-TI2V-5B~\citep{wan2025}, adapting projections via rank-16 LoRA in Stage~1 and freezing it thereafter. Given \(\pi_t\) and rolling KV cache \(\mathcal{H}_{t-1}\) over \(W{=}6\) blocks, denoiser \(\mathcal{D}_\theta\) averages \(K\) noise trajectories (\(\langle\cdot\rangle_\xi\), \(K{=}8\) at inference):
\begin{equation}
  \hat{s}_t = \bigl\langle\mathcal{D}_\theta(u_t,\pi_t,k_t,\mathcal{H}_{t-1})\bigr\rangle_{\xi}.
  \label{eq:world-update}
\end{equation}
During Stage~1 adaptation on source-isolated video and still latents, \(\mathcal{D}_\theta\) regresses the frozen-VAE clean target \(s_t\) of ground-truth frames under simulated single-sensor and dual-sensor outages:
\begin{equation}
  \mathcal{L}_{\mathrm{world}} = \mathbb{E}_{t,k_t,\xi}\bigl[\|\mathcal{D}_\theta(u_t,\pi_t,k_t,\mathcal{H}_{t-1})-s_t\|_2^2\bigr].
  \label{eq:world-loss}
\end{equation}
Visible and infrared tokens attend jointly within each block and causally across the \(W{=}6\) cached blocks, after which \(\hat{s}_t\) writes back at \(k{=}0\) into \(\mathcal{H}_t\) via self-rollout to close the temporal prior loop across blackouts; stills run with \(\mathcal{H}_{t-1}{=}\emptyset\).

\subsection{Modality-Asymmetric Zero-Phase Restoration Cascade}

Decoded onto the native grid, \(\hat{s}_t\) guides asymmetric restoration (Module~3) alongside six predicted mechanism scores for scattering, particles, visible noise, infrared noise and striping, extreme illumination, and temporal faults. Defining framewise peak phase \(p_t^m=\max\phi_t^m\), thermal restoration triggers when \(p_t^{\mathrm{ir}}>0\), while visible restoration triggers when \(p_t^{\mathrm{vi}}>0\) or illumination control \(\beta\in[0,1]\) exceeds \(\beta_{\mathrm{on}}\). Binary gate \(\rho_t^m\in\{0,1\}\) governs active branch \(\mathcal{R}_\psi^m\):
\begin{equation}
  r_t^m = x_t^m + \rho_t^m\bigl(\mathcal{R}_\psi^m(x_t,\hat{s}_t,\phi_t)-x_t^m\bigr).
  \label{eq:restore-identity}
\end{equation}
When \(\rho_t^m{=}0\), the multiplexer selects the zero-drift clean bypass, skipping both U-Nets so a clean stream reaches fusion bit-exact to \(x_t^m\) even when its companion is restored.

When \(\rho_t^m{=}1\), degraded observations couple multiplicative scattering or exposure loss with additive interference, motivating two four-scale U-Nets ordered by physics. Stage~A1 clears additive particles, sensor noise, and infrared stripes around world-anchored centers via spatial trust gates. Stage~A2 uses cleaned outputs, Stage~A1 features, \(\hat{s}_t\), and global statistics to recover fog and illumination.

\subsection{Signed Band-Bounded Detail Readout}

In bounded fusion (Module~4), a \(1{\times}1\) base luminance network blends restored pair \((r_t^{\mathrm{vi}},r_t^{\mathrm{ir}})\) with their pointwise maximum, adds a learned high-pass residual, and clips to \([0,1]\) to form base field \(y_t^0\). A parallel two-scale detail branch extracts fine edges \(\mathcal{B}_1=I-G\) and coarser structure \(\mathcal{B}_2=G-G^3\), with Gaussian smoother \(G\) and identity \(I\).

Here \(\mathcal{B}_1\) compares Sobel magnitudes and \(\mathcal{B}_2\) compares local standard deviations across restored streams. Temperature-scaled sigmoids of normalized contrast differences route signed band responses \(\mathcal{B}_j(r_t^m)\) into dominant detail \(d_{t,j}\), preserving the local gradient polarity of the clearer modality~\citep{xydeas2000qabf}. With base band \(b_{t,j}^0=\mathcal{B}_j(y_t^0)\) and source envelope \(C_{t,j}=\max_m|\mathcal{B}_j(r_t^m)|+\varepsilon\) (\(\varepsilon>0\)), bounded gain \(g_{t,j}\) injects detail within the source band envelope:
\begin{equation}
  \tilde{b}_{t,j} = \operatorname{clip}_{[-C_{t,j},C_{t,j}]}\!\bigl(b_{t,j}^0+g_{t,j}(d_{t,j}-b_{t,j}^0)\bigr).
  \label{eq:detail-bound}
\end{equation}
This clamp provides an exact pointwise band-coefficient bound \(|\tilde{b}_{t,j}|\le C_{t,j}\) and empirically curbs reconstructed luminance gradient overshoot (\cref{app:oral_verification}). Substituting \(\tilde{b}_{t,j}\) into the base bands gives fused luminance:
\begin{equation}
  y_t = \operatorname{clip}_{[0,1]}\!\left(y_t^0+\sum_{j=1}^{2}\bigl[\tilde{b}_{t,j}-\mathcal{B}_j(y_t^0)\bigr]\right),
  \label{eq:fused-luminance}
\end{equation}
which combines with gamut-scaled visible chromaticity to yield fused RGB. Pairing the frozen world encoder with task-conditioned sharpness, well-exposedness, or anatomical routing adapts this bounded readout across multi-focus, multi-exposure, and medical image fusion (\cref{app:crosstask}).

\subsection{Two-Stage Training Objective}\label{sec:training-objective}

In Stage~2, with the adapted 2.54B world backbone frozen, the restoration cascade and renderer train jointly under
\begin{equation}
  \mathcal{L}_{\mathrm{total}} = \mathcal{L}_{\mathrm{restore}}+\mathcal{L}_{\mathrm{fuse}}.
  \label{eq:training-objective}
\end{equation}
Here \(\mathcal{L}_{\mathrm{restore}}\) supervises Stage~A1 on additive-cleaned intermediate references and Stage~A2 on final clean references (plus exposure-boosted visible targets under active \(\beta\)) via pixel, structural, chroma, and stripe consistency, while \(\mathcal{L}_{\mathrm{fuse}}\) pairs intensity-salience matching with gradient alignment, two-scale band matching, and excess-gradient regularization (\cref{sec:setup,app:details}).

%% file: tables/tab1_omnideg.tex
\begin{table*}[t]
\caption{Comparison on \textbf{Track~C (OmniDeg-Bench)}, spanning 216 pairs across 9 degradations at native resolution. \textbf{Bold} and \underline{underline} mark top and runner-up scores. \emph{Blind} (\texttt{Yes}) denotes single-pass inference without prompts or manual routing; AMG-Fuse routes condition-specific weights and Text-IF uses oracle text prompts.}
\label{tab:omnideg}
\begin{center}
\begin{scriptsize}
\setlength{\tabcolsep}{3.6pt}
\begin{tabular}{lc|ccccccc|ccccc}
\toprule
Method & Blind & PSNR$_{\max}\uparrow$ & SSIM$\uparrow$ & VIF$\uparrow$ & MI$\uparrow$ & FMI$\uparrow$ & Q$_{\mathrm{abf}}\uparrow$ & N$_{\mathrm{abf}}\downarrow$ & Q$_{\mathrm{MI}}\uparrow$ & Q$_{\mathrm{G}}\uparrow$ & Q$_{\mathrm{M}}\uparrow$ & Q$_{\mathrm{S}}\uparrow$ & Q$_{\mathrm{CV}}\downarrow$ \\
\midrule
EvoFuse~\citep{liu2026evofuse}       & Yes    & 15.57 & 0.4369 & 0.2152 & 1.921 & 0.3773 & 0.4108 & 0.3920 & 0.2744 & 0.2785 & 0.3418 & 0.5228 & 615.8 \\
SDMFusion~\citep{liu2026sdmfusion}   & Yes    & 16.38 & 0.4049 & 0.2224 & 2.054 & 0.3188 & 0.3665 & 0.4031 & 0.2923 & 0.2620 & 0.2753 & 0.4777 & 700.5 \\
ReCoFuse~\citep{zhang2026recofuse}   & Yes    & 16.68 & 0.4516 & 0.2171 & 1.879 & 0.2774 & 0.3377 & 0.4078 & 0.2643 & 0.2095 & 0.2102 & 0.5252 & 869.4 \\
TemCoCo~\citep{gong2025temcoco}      & Yes    & 16.90 & 0.4695 & 0.2029 & 2.179 & 0.3253 & 0.3707 & 0.4634 & 0.3124 & 0.2381 & 0.2092 & 0.5604 & 654.1 \\
AWFusion~\citep{li2026awfusion}      & Yes    & 17.15 & 0.4409 & 0.2251 & 2.045 & 0.3496 & 0.3935 & 0.4034 & 0.2885 & 0.2633 & 0.2971 & 0.5262 & 640.0 \\
AMG-Fuse~\citep{li2026amgfuse}       & Routed & 18.04 & 0.4499 & 0.2310 & 2.023 & 0.3109 & 0.3694 & 0.3869 & 0.2837 & 0.2483 & 0.2503 & 0.5257 & 712.7 \\
P2Fusion~\citep{shi2026p2fusion}     & Yes    & 18.74 & 0.4305 & 0.2136 & 2.077 & 0.3406 & 0.3874 & 0.4162 & 0.2930 & 0.2490 & 0.2853 & 0.5099 & 732.1 \\
OmniFuse~\citep{zhang2025omnifuse}   & Yes    & 18.16 & \underline{0.5326} & 0.2202 & 2.333 & 0.2756 & 0.2804 & \underline{0.2158} & 0.3349 & 0.2022 & 0.2311 & 0.5884 & 636.5 \\
Text-IF~\citep{yi2024textif}         & Oracle & \underline{20.65} & 0.5235 & \underline{0.3091} & \underline{2.877} & \textbf{0.5462} & \textbf{0.5151} & 0.2924 & \underline{0.4047} & \underline{0.3834} & \underline{0.6464} & \underline{0.6307} & \underline{544.4} \\
\midrule
\rowcolor{RowTint}
\textbf{OmniSpec-World (Ours)}       & \textbf{Yes} & \textbf{25.36} & \textbf{0.6338} & \textbf{0.3122} & \textbf{3.694} & \underline{0.5400} & \underline{0.4956} & \textbf{0.1072} & \textbf{0.5228} & \textbf{0.4012} & \textbf{0.6855} & \textbf{0.7281} & \textbf{506.6} \\
\bottomrule
\end{tabular}
\end{scriptsize}
\end{center}
\end{table*}

%% file: sections/experiments.tex
\section{Experiments}\label{sec:exp}

\input{tables/tab2_clean_weather}

\subsection{Experimental Setup}\label{sec:setup}

\paragraph{Datasets and Benchmarks.}
We evaluate five tracks across clean stills, adverse weather, compound corruptions, video, and cross-task fusion. Track~A spans MSRS~\citep{tang2022msrs}, LLVIP~\citep{jia2021llvip}, M3FD~\citep{liu2022m3fd}, RoadScene, TNO, and FMB~\citep{liu2023fmb}; Track~B uses published AWMM-100K~\citep{li2026awfusion} and HDO splits; and Track~C (OmniDeg-Bench) covers nine atmospheric, optical, illumination, and sensor corruptions. Video spans all RefRT~\citep{yu2026refrt}, VT-MOT~\citep{zhu2024vtmot}, M3SVD~\citep{tang2026videofusion}, and HDO streams plus Track~D blackout, AGC flicker, and four-way outage suites. Track~E tests Lytro, MFFW, MEFB~\citep{zhang2021mefb}, and Harvard scans, exceeding 2.35 million full-resolution inference evaluations (\cref{app:benchmark_integrity}).

\paragraph{Compared Methods.}
Competitors run official checkpoints at native resolution: spatial and semantic fusion (EvoFuse, SIBA, P2Fusion)~\citep{liu2026evofuse,wang2025siba,shi2026p2fusion}, degradation-aware and weather fusion (oracle-prompted Text-IF, OmniFuse, AWFusion, AMG-Fuse, and reverse-SDE ReCoFuse)~\citep{yi2024textif,zhang2025omnifuse,li2026awfusion,li2026amgfuse,zhang2026recofuse}, and video fusion (VideoFusion, TemCoCo, SDMFusion)~\citep{tang2026videofusion,gong2025temcoco,liu2026sdmfusion}. Track~E compares fifteen specialists including StackMFF-V2~\citep{xie2025stackmff}, DB-MFIF~\citep{zhang2024dbmfif}, SwinFusion~\citep{ma2022swinfusion}, MEFLUT~\citep{jiang2023meflut}, MEFNet~\citep{ma2020mefnet}, DPE-MEF~\citep{han2022dpemef}, CDDFuse~\citep{zhao2023cddfuse}, GeSeNet~\citep{li2023gesenet}, and MATR~\citep{tang2022matr} (\cref{app:crosstask}).

\paragraph{Evaluation Metrics.}
Spatial quality pairs max-source fidelity \(\mathrm{PSNR}_{\max}{=}\max_m\mathrm{PSNR}(y,x^m)\) with complementary structural, information, and edge metrics (SSIM, VIF, MI, FMI, SCD, \(Q_{\mathrm{abf}}\)~\citep{xydeas2000qabf}, artifact ratio \(N_{\mathrm{abf}}\), and perceptual \(Q_{\mathrm{MI}}\), \(Q_{\mathrm{G}}\), \(Q_{\mathrm{M}}\), \(Q_{\mathrm{S}}\), \(Q_{\mathrm{CV}}\)~\citep{chen2007qcv}). Video continuity uses MS2R~\citep{zhao2025univf}, MMCI and \(J_\alpha\)~\citep{li2026ftpfusion}, chunk-seam ratio \(R_{\mathrm{seam}}\), \(E_{\mathrm{warp}}\), and LPIPS. Frozen SegFormer-B0 and YOLOX score degraded FMB mIoU, M3FD \(\mathrm{AP@50}\), and VT-MOT outage MOTA and IDF1 under identical thresholds~\citep{xie2021segformer,ge2021yolox}, while Track~E uses \(Q_{\mathrm{Y}}\) and MEF-SSIM~\citep{ma2015mefssim}\ifdefined\ARXIVMODE. Evaluating fidelity, temporal continuity, and frozen downstream perception jointly ensures that artifact suppression translates into real semantic utility\fi.

\paragraph{Implementation and Training Details.}
Our world backbone adapts the twenty-block Wan2.2 prefix~\citep{wan2025} via low-rank projections, a rolling six-block cache, and multi-trajectory averaging, paired with a compact restoration and band-bounded readout optimized under dual-rate AdamW and exponential moving averages (\cref{app:details}). Same-GPU synchronized H100 profiling confirms practical streaming efficiency within standard memory budgets, running native still pairs on a \(12\)\,GB GPU and eight-frame causal video chunks on a \(16\)\,GB GPU (\cref{app:perception_runtime}).

\ifdefined\ARXIVMODE\else
\input{tables/tab3_video_mmci}
\fi

\subsection{Unified All-Condition Image Fusion}

On OmniDeg-Bench, blind OmniSpec-World outperforms every blind competitor and surpasses oracle-prompted Text-IF in multiscale fidelity and perceptual quality, reaching \(Q_{\mathrm{M}}{=}0.6855\) and \(Q_{\mathrm{CV}}{=}506.6\) (\cref{tab:omnideg}, \cref{app:image_benchmarks}). Two mechanisms drive this gain. First, asymmetric zero-phase gating routes uncorrupted streams through a bit-exact restoration bypass whenever corruption strikes one sensor, preventing cross-modal blur on clean textures. Second, clearing additive particles, sensor noise, and infrared stripes prior to scattering recovery suppresses interference before low-transmission gain can amplify it. Signed two-scale band transfer within source envelopes cuts \(N_{\mathrm{abf}}\) nearly threefold below Text-IF and lowers empirical Sobel overshoot by \(26.8\%\) (\cref{app:oral_verification}).

\begin{figure*}[t]
  \centering
  \includegraphics[width=\ifdefined\ARXIVMODE 0.985\textwidth\else 0.92\textwidth\fi]{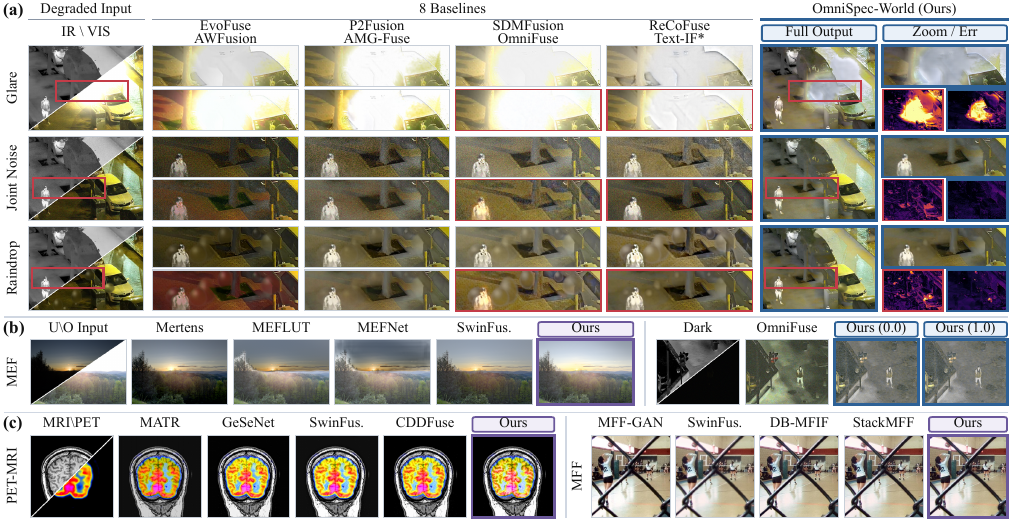}
  \caption{Asymmetric qualitative comparison across four imaging domains. (a) Glare, joint noise, and raindrops pairing eight \(2{\times}4\) baseline ROI zooms against OmniSpec-World and pixel error maps (OmniFuse vs.\ Ours). (b) Six-method MEF and night-as-day modulation. (c) Six-method PET-MRI and five-method MFF.}
  \label{fig:qualitative}
\end{figure*}

Across Track~A clean stills and Track~B adverse weather, the same unified VIS-IR checkpoint sustains high fidelity without condition routing (\cref{tab:clean_weather}). On clean pairs, exact restoration bypass preserves native textures and thermal targets, raising \(\mathrm{PSNR}_{\max}\) to \(31.12\)\,dB alongside top SSIM, MI, and lowest \(N_{\mathrm{abf}}\). Across the weather suite, single-pass OmniSpec-World leads weighted \(\mathrm{PSNR}_{\max}\), SSIM, and MI while cutting \(N_{\mathrm{abf}}\) to \(0.1469\) and sweeping field-observed HDO metrics. Qualitatively (\cref{fig:qualitative}), OmniSpec-World penetrates headlight glare, clears joint sensor noise and raindrops, brightens dark intersections via \(\beta\), and suppresses edge halos across MEF, PET-MRI, and MFF.

\ifdefined\ARXIVMODE\else
\begin{figure*}[t]
  \centering
  \includegraphics[width=0.995\textwidth]{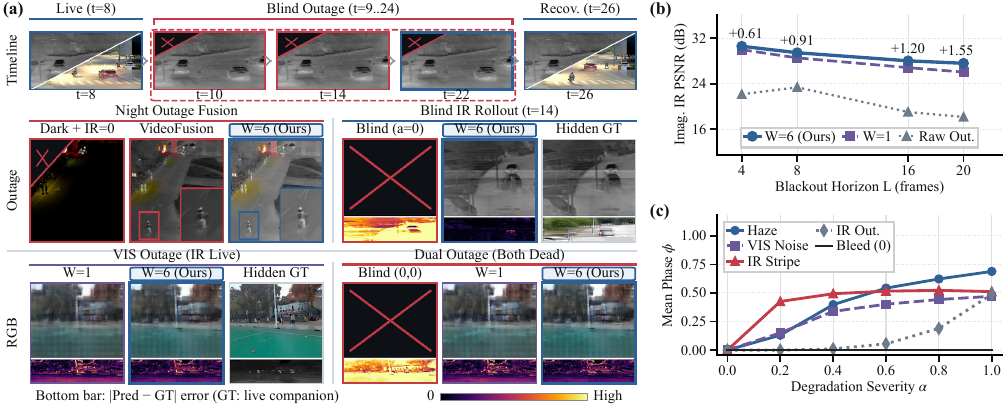}
  \caption{Causal world imagination and calibration. (a) Sixteen-frame blind outage timeline (\(t{=}9..24\)), nighttime pedestrian outage fusion and blind thermal rollout, and full-frame VIS and dual-camera blackout imagination with pixel error bars. (b) Blind thermal rollout across \(L\). (c) CN-BDF severity calibration (\(\rho_{\max}{=}1.00\), zero bleed).}
  \label{fig:imagination}
\end{figure*}

\input{tables/tab4_mechanism_crosstask}
\fi

\subsection{Causal Video Fusion and Outage Imagination}

\ifdefined\ARXIVMODE

\input{tables/tab3_video_mmci}
\begin{figure*}[t]
  \centering
  \includegraphics[width=1.00\textwidth]{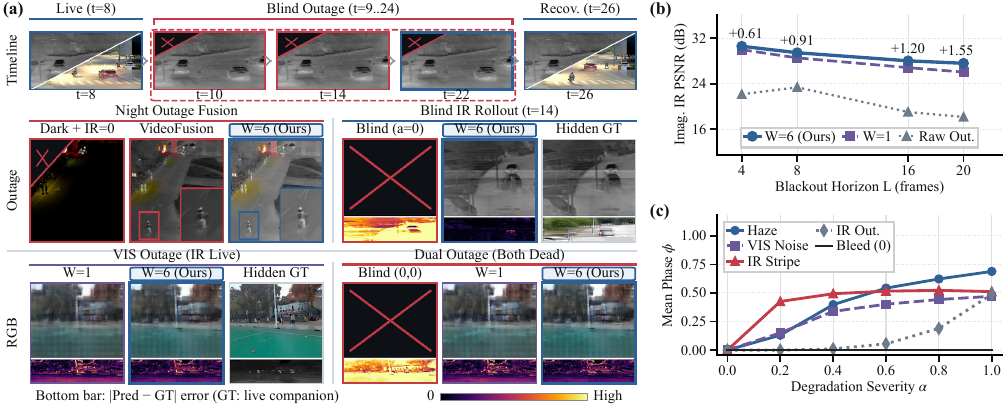}
  \caption{Causal world imagination and calibration. (a) Sixteen-frame blind outage timeline (\(t{=}9..24\)), nighttime pedestrian outage fusion and blind thermal rollout, and full-frame VIS and dual-camera blackout imagination with pixel error bars. (b) Blind thermal rollout across \(L\). (c) CN-BDF severity calibration (\(\rho_{\max}{=}1.00\), zero bleed).}
  \label{fig:imagination}
\end{figure*}
\fi

Multi-frame sensor dropouts confirm why persistent world memory outperforms framewise or short-window blending (\cref{tab:video}). During blind thermal blackouts on Track~D, short-window baselines suffer abrupt contrast drift as missing frames disrupt temporal correspondence. Propagating six cached latent blocks reconstructs missing thermal structure across the outage, sweeping every blackout spatial metric, lowering blackout \(\mathrm{MS2R}\) to \(0.2085\), and attaining runner-up AGC flicker stability (\(\mathrm{MMCI}{=}2.302\), \(J_\alpha{=}0.2192\)) with zero chunk-seam spikes (\(R_{\mathrm{seam}}{=}0.8932\)). Across all 149 full-length RefRT and VT-MOT videos (\cref{tab:clean_weather}(a), \cref{app:oral_verification}), closed-loop causal streaming with clean-endpoint memory writeback surpasses every external baseline in spatial fidelity and artifact suppression while tying for top clean temporal smoothness (\(\mathrm{MS2R}{=}0.1991\)).

To isolate latent world imagination from static copying, we evaluate blind multi-horizon thermal rollouts with infrared availability set to zero (\cref{fig:imagination}(a,b)). Six-block memory sustains sharp thermal structure across extended outages, widening its fidelity gain over single-block memory up to \(+1.55\)\,dB at twenty frames. Across four-way modality outages (\cref{app:oral_verification}), six-block memory cuts decoded LPIPS by over \(17\%\) under both IR and VIS blackouts. Calibration sweeps confirm that peak CN-BDF phases track corruption severity monotonically (\(\rho_{\max}{=}1.000\) across all five sweeps; mean-phase \(\rho{=}0.966\)) with zero cross-modality bleed and \(0.9813\) infrared fault-detection AUROC on held-out pairs (\cref{fig:imagination}(c)).

\subsection{Downstream Perception and Cross-Task Transfer}

\ifdefined\ARXIVMODE
\input{tables/tab4_mechanism_crosstask}
\fi

Faithful scene recovery elevates frozen downstream perception well above single-modality bounds (\cref{tab:mechanism_crosstask}(a), \cref{app:oral_verification}). Across five severe corruptions on FMB, OmniSpec-World reaches \(31.58\%\) mean SegFormer-B0 mIoU (\(+8.45\) percentage points above Visible RGB and \(+11.36\) above EvoFuse) while leading degraded M3FD YOLOX detection above both individual sensors. Under downstream VT-MOT tracking across blind sixteen-frame thermal outages with identical frozen detector thresholds (\cref{app:oral_verification}), freezing the last fused frame collapses to negative MOTA, whereas OmniSpec-World sustains positive MOTA matching the oracle-clean stream while halving fused LPIPS below VideoFusion and EvoFuse.

Pairing our frozen 2.54B world encoder with lightweight task-conditioned readouts transfers bounded band routing across multi-focus, multi-exposure, and medical imaging (\cref{tab:mechanism_crosstask}(c), \cref{app:crosstask}). Sharpness routing leads five of six metrics including \(Q_{\mathrm{Y}}\), \(Q_{\mathrm{abf}}\), and \(N_{\mathrm{abf}}\) on Lytro and MFFW against six specialists including StackMFF-V2, well-exposedness routing sweeps all seven MEFB metrics (with frozen world features cutting \(Q_{\mathrm{CV}}\) by \(10.3\%\)), and medical routing leads \(Q_{\mathrm{abf}}\) and SCD on all three Harvard tasks.

\subsection{World-Model Controls and Matched Ablations}

Controlled interventions on the 2.54B world backbone verify every CN-BDF mechanism (\cref{tab:mechanism_crosstask}(b), \cref{app:oral_verification}). Adapting frozen Wan2.2 via rank-16 LoRA cuts long-horizon rollout MSE by \(78.2\%\) across three random seeds, whereas withholding availability conditioning (\emph{Blind-\(a\)}) drives rollout error back near the unadapted baseline. Removing adaptive prior-variance scaling (\emph{Fixed-\(v\)}) inflates clean-sensor latent error over thirteenfold, while deterministic zero-noise regression loses \(7.40\)\,dB clean thermal fidelity relative to CN-BDF and trails consistently across single-sensor and dual-sensor outages (\cref{app:oral_verification}).

Matched 3,200-step from-scratch readout ablations isolate each architectural link (\cref{tab:mechanism_crosstask}(b), \cref{app:oral_verification}). On static degraded FMB, collapsing the two-stage cascade or omitting the joint band head and gradient loss lowers mIoU by \(0.72\) and \(1.50\) percentage points while world conditioning lifts extreme-low-light mIoU by \(+1.84\) percentage points. Under dynamic sixteen-frame IR, VIS, and dual video blackouts, removing the world prior collapses mean fused \(\mathrm{PSNR}_{\max}\) by \(5.00\)\,dB (\(19.40\) to \(14.40\)\,dB, vs.\ \(19.85\)\,dB for full OmniSpec-World) and loses dual-outage object tracking completely, confirming that closed-loop causal latent world memory, asymmetric zero-phase restoration, and source-bounded detail synthesis act synergistically to sustain physical scene geometry, radiometric stability, and downstream semantic contrast across extended multi-sensor camera dropouts (\cref{app:oral_verification}).

%% file: tables/tab2_clean_weather.tex
\begin{table*}[t]
\caption{Unified evaluation of our sole released checkpoint on \textbf{Track~A} (1,958 clean pairs; all 149 full RefRT and VT-MOT videos covering 131,475 frames) and \textbf{Track~B} (2,105 weather pairs: 1,973 strictly unseen plus 132 compound). \emph{1-pass}/\emph{2-pass} denote single vs.\ sequential inference; \emph{blind} denotes unknown degradation.}
\label{tab:clean_weather}
\begin{center}
\begin{scriptsize}
\setlength{\tabcolsep}{4.0pt}
\begin{tabular}{l|ccccc|ccc|ccc}
\toprule
\multicolumn{12}{c}{\textbf{(a) Track A: Clean Stills (1,958 Pairs Weighted) and Full-Sequence Video Benchmarks (RefRT: 48,815 Frames; VT-MOT: 82,660 Frames)}} \\
\midrule
 & \multicolumn{5}{c|}{Clean Stills (1,958 Pairs)} & \multicolumn{3}{c|}{RefRT (31 Sequences)} & \multicolumn{3}{c}{VT-MOT (118 Sequences)} \\
Method & PSNR$_{\max}\uparrow$ & SSIM$\uparrow$ & MI$\uparrow$ & Q$_{\mathrm{abf}}\uparrow$ & N$_{\mathrm{abf}}\downarrow$ & PSNR$_{\max}\uparrow$ & SSIM$\uparrow$ & N$_{\mathrm{abf}}\downarrow$ & PSNR$_{\max}\uparrow$ & SSIM$\uparrow$ & N$_{\mathrm{abf}}\downarrow$ \\
\midrule
EvoFuse~\citep{liu2026evofuse}       & 18.65 & \underline{0.7014} & 2.739 & 0.6410 & 0.1425 & 19.05 & 0.729 & 0.111 & 16.97 & 0.689 & 0.135 \\
SDMFusion~\citep{liu2026sdmfusion}   & 20.17 & 0.6443 & 3.128 & 0.6117 & 0.1787 & 20.58 & 0.707 & 0.144 & 21.31 & 0.660 & 0.178 \\
ReCoFuse~\citep{zhang2026recofuse}   & 19.62 & 0.5844 & 2.772 & 0.4461 & 0.3183 & 20.10 & 0.690 & 0.221 & 19.19 & 0.619 & 0.310 \\
TemCoCo~\citep{gong2025temcoco}      & 21.92 & 0.6447 & 3.134 & 0.4715 & 0.3810 & 20.70 & 0.655 & 0.380 & 19.05 & 0.644 & 0.310 \\
VideoFusion~\citep{tang2026videofusion} & 22.98 & 0.6951 & 3.577 & 0.4443 & 0.1254 & 21.37 & 0.714 & 0.124 & 19.56 & 0.683 & 0.111 \\
P2Fusion~\citep{shi2026p2fusion}     & 26.78 & 0.6840 & 3.179 & 0.6118 & 0.1814 & 24.44 & 0.720 & 0.139 & 26.79 & 0.680 & 0.154 \\
SIBA~\citep{wang2025siba}            & \underline{28.91} & 0.6977 & \underline{4.353} & \textbf{0.6836} & \underline{0.1063} & \underline{24.98} & \underline{0.732} & \underline{0.101} & \underline{26.82} & \underline{0.692} & \underline{0.096} \\
\rowcolor{RowTint}
\textbf{OmniSpec-World (Ours)}       & \textbf{31.12} & \textbf{0.7036} & \textbf{4.633} & \underline{0.6483} & \textbf{0.0893} & \textbf{26.63} & \textbf{0.742} & \textbf{0.050} & \textbf{28.28} & \textbf{0.692} & \textbf{0.090} \\
\midrule
\multicolumn{12}{c}{\textbf{(b) Track B: Published Adverse-Weather Benchmark (AWMM-100K + HDO, 2,105 Pairs Weighted and Representative Cohorts)}} \\
\midrule
 & \multicolumn{5}{c|}{All-Weather Weighted Mean (2,105 Pairs)} & \multicolumn{3}{c|}{Test\_3 (Rain+Snow)} & \multicolumn{3}{c}{HDO Field (Observed)} \\
Method (Inference Mode) & PSNR$_{\max}\uparrow$ & SSIM$\uparrow$ & MI$\uparrow$ & Q$_{\mathrm{abf}}\uparrow$ & N$_{\mathrm{abf}}\downarrow$ & PSNR$_{\max}\uparrow$ & Q$_{\mathrm{abf}}\uparrow$ & N$_{\mathrm{abf}}\downarrow$ & PSNR$_{\max}\uparrow$ & Q$_{\mathrm{abf}}\uparrow$ & N$_{\mathrm{abf}}\downarrow$ \\
\midrule
AMG-Fuse (1-pass)                    & 17.06 & 0.5810 & 2.470 & \underline{0.4260} & 0.3855 & 22.97 & 0.4617 & \underline{0.2209} & \underline{24.83} & \underline{0.5663} & 0.2040 \\
AMG-Fuse (2-pass)                    & 17.35 & 0.5899 & 2.507 & \textbf{0.4315} & 0.3785 & 23.19 & \textbf{0.4959} & \textbf{0.2001} & 19.08 & 0.4845 & 0.4230 \\
AWFusion (1-pass, blind)             & \underline{17.58} & \underline{0.6277} & \underline{2.595} & 0.3879 & \underline{0.2203} & \underline{25.37} & 0.4423 & 0.3139 & 21.90 & 0.5455 & \underline{0.1209} \\
AWFusion (2-pass)                    & 17.10 & 0.6070 & 2.363 & 0.4226 & 0.3785 & 24.29 & 0.4349 & 0.3703 & 22.94 & 0.5330 & 0.3131 \\
\rowcolor{RowTint}
\textbf{OmniSpec-World (1-pass, blind)} & \textbf{18.52} & \textbf{0.6529} & \textbf{3.010} & 0.4131 & \textbf{0.1469} & \textbf{28.39} & \underline{0.4768} & 0.2287 & \textbf{28.89} & \textbf{0.5786} & \textbf{0.0865} \\
\bottomrule
\end{tabular}
\end{scriptsize}
\end{center}
\end{table*}

%% file: tables/tab3_video_mmci.tex
\begin{table*}[t]
\caption{Video evaluation on \textbf{Track~D (TempWorld-Bench)} and clean streams via MS2R$\downarrow$~\citep{zhao2025univf}, MMCI$\downarrow$, $J_\alpha\downarrow$~\citep{li2026ftpfusion}, and boundary jump ratio $R_{\mathrm{seam}}$ (${>}1$ amplifies seams; ${\le}1$ indicates zero chunk-seam spike). OmniSpec-World leads clean fidelity and motion smoothness, sweeps blackout spatial recovery, and ranks top-two across AGC flicker stability.}
\label{tab:video}
\begin{center}
\begin{scriptsize}
\setlength{\tabcolsep}{1.75pt}
\begin{tabular}{@{}l|ccccc|ccccccc|ccc@{}}
\toprule
 & \multicolumn{5}{c|}{Clean Video (18 Sequences)} & \multicolumn{7}{c|}{Blind Thermal Shutter Blackout (12 Sequences)} & \multicolumn{3}{c}{AGC Flicker (12)} \\
Method & PSNR$_{\max}\uparrow$ & MI$\uparrow$ & Q$_{\mathrm{abf}}\uparrow$ & N$_{\mathrm{abf}}\downarrow$ & MS2R$\downarrow$ & PSNR$\uparrow$ & SSIM$\uparrow$ & MI$\uparrow$ & VIF$\uparrow$ & Q$_{\mathrm{abf}}\uparrow$ & N$_{\mathrm{abf}}\downarrow$ & MS2R$\downarrow$ & MMCI$\downarrow$ & $J_\alpha\downarrow$ & $R_{\mathrm{seam}}$ \\
\midrule
EvoFuse~\citep{liu2026evofuse}          & 17.68 & 3.590 & \textbf{0.800} & 0.104 & \textbf{0.1991} & 15.12 & 0.6238 & 4.053 & 0.3752 & \underline{0.7559} & \underline{0.1043} & 0.2314 & 2.490 & 0.2811 & 1.0080 \\
SDMFusion~\citep{liu2026sdmfusion}      & 20.37 & 3.341 & 0.766 & 0.124 & 0.2412 & 13.58 & 0.5965 & 4.143 & 0.3881 & 0.7321 & 0.1265 & 0.2415 & \textbf{1.567} & \textbf{0.0923} & 0.9715 \\
TemCoCo~\citep{gong2025temcoco}         & 21.33 & 3.790 & 0.661 & 0.329 & 0.2353 & 17.89 & 0.5942 & 4.192 & 0.3079 & 0.6393 & 0.3247 & 0.5721 & 2.510 & 0.2413 & 0.9414 \\
P2Fusion~\citep{shi2026p2fusion}        & \underline{23.74} & 3.477 & 0.729 & 0.145 & 0.2016 & 17.01 & 0.6171 & 3.788 & 0.3320 & 0.6865 & 0.1562 & \textbf{0.1987} & 2.427 & 0.2281 & 0.9089 \\
AMG-Fuse~\citep{li2026amgfuse}          & 23.12 & 3.050 & 0.738 & 0.127 & 0.2160 & 15.26 & 0.6053 & 3.096 & 0.3636 & 0.7089 & 0.1744 & 0.3243 & 2.633 & 0.2651 & 0.9033 \\
AWFusion~\citep{li2026awfusion}         & 20.32 & 3.905 & 0.767 & 0.148 & 0.2228 & 17.58 & 0.6330 & \underline{4.433} & \underline{0.4056} & 0.7372 & 0.1720 & 0.2777 & 2.501 & 0.2550 & \underline{0.8950} \\
VideoFusion~\citep{tang2026videofusion} & 23.20 & \underline{4.120} & 0.631 & \underline{0.101} & 0.2138 & \underline{18.96} & \underline{0.6391} & 4.429 & 0.3135 & 0.6382 & 0.1151 & 0.2346 & 2.697 & 0.2733 & 0.9312 \\
\midrule
\rowcolor{RowTint}
\textbf{OmniSpec-World (Ours)}          & \textbf{29.16} & \textbf{5.245} & \underline{0.778} & \textbf{0.049} & \textbf{0.1991} & \textbf{20.55} & \textbf{0.6415} & \textbf{6.140} & \textbf{0.4667} & \textbf{0.7708} & \textbf{0.0508} & \underline{0.2085} & \underline{2.302} & \underline{0.2192} & \textbf{0.8932} \\
\bottomrule
\end{tabular}
\end{scriptsize}
\end{center}
\end{table*}

%% file: tables/tab4_mechanism_crosstask.tex
\begin{table*}[t]
\caption{Downstream perception, 2.54B world controls, matched ablations, and cross-task transfer. (a) Degraded FMB SegFormer-B0 and M3FD YOLOX with single-modality bounds. (b) World controls ($W{=}6$ 3-seed rollout; \emph{Out.}: mean fused $\mathrm{PSNR}_{\max}$ across 16f IR/VIS/Dual blackouts) and 3.2k ablations. (c) Track~E specialists.}
\label{tab:mechanism_crosstask}
\begin{center}
\begin{scriptsize}
\setlength{\tabcolsep}{3.1pt}
\begin{tabular}{l|cc|l|cccc|l|ccc}
\toprule
\multicolumn{3}{c|}{\textbf{(a) Degraded Perception}} & \multicolumn{5}{c|}{\textbf{(b) 2.54B World Controls \& Matched Ablation}} & \multicolumn{4}{c}{\textbf{(c) Track E vs.\ Specialists}} \\
\midrule
Method & FMB mIoU & M3FD AP & Variant / Config & H16$\downarrow$ & Occ.$\downarrow$ & Out.$\uparrow$ & FMB & Task (Dataset) & Metric & Best Spec. & \textbf{Ours} \\
\midrule
Thermal IR        & 16.38\% & 0.2007 & Frozen Wan2.2 (0k) & 1.1375 & 0.9552 & 14.30 & $\cdot$ & MFF (Lytro) & Q$_{\mathrm{Y}}\uparrow$ & 0.9840 & \cellcolor{RowTint}\textbf{0.9849} \\
P2Fusion          & 16.37\% & 0.2214 & Blind-$a$ ($W{=}6$, 1k) & 0.9881 & 0.8728 & 14.51 & $\cdot$ & MFF (Lytro) & N$_{\mathrm{abf}}\downarrow$ & 0.0028 & \cellcolor{RowTint}\textbf{0.0012} \\
EvoFuse           & 20.22\% & \underline{0.2431} & $W{=}1$ CN-BDF (3.2k) & 0.2873 & 0.5584 & \underline{19.17} & $\cdot$ & MFF (MFFW) & Q$_{\mathrm{Y}}\uparrow$ & 0.9780 & \cellcolor{RowTint}\textbf{0.9816} \\
Simple Max        & 21.10\% & 0.2327 & \cellcolor{RowTint}\textbf{$W{=}6$ CN-BDF (Ours)} & \cellcolor{RowTint}\textbf{0.2482} & \cellcolor{RowTint}\textbf{0.4932} & \cellcolor{RowTint}\textbf{19.85} & \cellcolor{RowTint}\textbf{31.58\%} & MEF (MEFB) & MEF-SSIM & 0.9258 & \cellcolor{RowTint}\textbf{0.9291} \\
Visible RGB       & \underline{23.13\%} & 0.2309 & \cellcolor{RowTint}\textbf{Full Matched (3.2k)} & \cellcolor{RowTint}$\cdot$ & \cellcolor{RowTint}$\cdot$ & \cellcolor{RowTint}\textbf{19.40} & \cellcolor{RowTint}\textbf{30.02\%} & MEF (MEFB) & N$_{\mathrm{abf}}\downarrow$ & 0.0203 & \cellcolor{RowTint}\textbf{0.0132} \\
\cellcolor{RowTint}\textbf{OmniSpec-World} & \cellcolor{RowTint}\textbf{31.58\%} & \cellcolor{RowTint}\textbf{0.3027} & w/o World Prior (3.2k) & $\cdot$ & $\cdot$ & 14.40 & \underline{29.75\%} & MIF (Harvard) & Q$_{\mathrm{abf}}\uparrow$ & 0.6966 & \cellcolor{RowTint}\textbf{0.7411} \\
\textit{Gain vs.\ RGB} & \textit{+8.45 pp} & \textit{+0.0718} & w/o Casc.\ / Band+Loss & $\cdot$ & $\cdot$ & $\cdot$ & 29.30 / 28.52\% & \textit{Frozen-WM} & \textit{All 4} & \textit{15 Spec.} & \cellcolor{RowTint}\textbf{1st} \\
\bottomrule
\end{tabular}
\end{scriptsize}
\end{center}
\end{table*}

%% file: sections/conclusion.tex
\section{Conclusion}\label{sec:conclusion}

OmniSpec-World brings world models to registered visual fusion by casting image and video fusion as persistent causal scene estimation and missing-modality imagination under sensor degradation: infer persistent dynamics, selectively restore degraded streams, and render complementary detail within source band envelopes. Routing clean sensors via bit-exact bypass while propagating six-block latent memory across thermal, visible, and dual outages enables one unified VIS-IR checkpoint to deliver crisp fidelity across clean stills, compound corruptions, 149 full-length videos, and downstream perception, while its frozen world encoder with task-conditioned readouts transfers across multi-focus, multi-exposure, and medical fusion. Coupling reliability-conditioned multispectral world models with active exposure control, viewpoint planning, scheduled sensor recalibration, and complementary radar, event-camera, or lidar modalities offers a compelling foundation for dependable embodied perception across unstructured and extreme real-world operating environments.

%% file: sections/statements.tex
\section*{AI Use Statement}

Large language model tools assisted with code refactoring, benchmark audit verification, literature organization, and manuscript language editing under direct author supervision. All problem formulations, experimental designs, primary metric computations, statistical analyses, and scientific claims were conceived, verified against raw experimental artifacts, and approved by the authors.

\section*{Impact Statement}

This work advances visual image and video fusion toward dependable physical perception under adverse weather, darkness, and transient sensor dropouts. Positive societal impacts include safer navigation for autonomous vehicles, nighttime service robotics, and aerial search-and-rescue operations in low-visibility environments. Because visible-thermal sensing can also be deployed in monitoring or surveillance settings, practical deployments should adhere to applicable privacy, consent, and governance standards.

%% file: sections/appendix.tex
\section{Benchmark Scale Ledger, Source Isolation, and Evaluation Integrity}
\label{app:benchmark_integrity}

Our evaluation spans more than 2.35 million full-resolution paired inference evaluations across clean stills, adverse weather, compound sensor corruptions, continuous video streams, modality outages, downstream perception, and cross-task transfer. Here 2.35 million counts cumulative full-resolution paired model forward evaluations across all compared methods, degradation schedules, multi-horizon rollouts, and factorial or ablation arms (exceeding $1.85\text{M}$ full-video frame inferences from $131{,}475$ native frames across eight full-coverage methods and streaming regimes, plus $>0.50\text{M}$ multi-condition image, weather, perception, and ablation evaluations). \cref{tab:app_ledger} separates Stage~1 and Stage~2 training provenance from held-out test assets. Across Tracks~A through D and downstream perception, every comparison runs our single unified \textbf{OmniSpec-World} VIS-IR checkpoint, while Track~E pairs the same frozen 2.54B world encoder with lightweight task-conditioned readouts; all external competitors run official author-released checkpoints at native resolution without post-processing.

\begin{table}[!ht]
\caption{Complete training, calibration, validation, and held-out test asset ledger across all stages and five evaluation tracks.}
\label{tab:app_ledger}
\begin{center}
\begin{scriptsize}
\resizebox{\textwidth}{!}{%
\setlength{\tabcolsep}{2.4pt}
\begin{tabular}{@{}llrrl@{}}
\toprule
Stage / Track & Constituent Source Datasets \& Splits & Seq. & Pairs / Frames & Role \& Isolation Protocol \\
\midrule
Stage~1 World & M3SVD (102), VT-MOT (80), RefRT (43); LLVIP (12,025), M3FD (3,550), MSRS (1,083) \texttt{TRAIN} & 225 & 16,658p; 33f/seq & 2.54B LoRA + CN-BDF ($256{\times}384$, $384{\times}512$) \\
Calib.\ \& \texttt{DEV} & Bridge/energy on \texttt{TRAIN}; M3SVD \texttt{DEV} (54) + 61 occ.\ clips & 115 & 2,013 frames & Ridge prior fit, threshold \& depth selection \\
Stage~2 Readout & Audited \texttt{TRAIN} stills + pHash-clean AWMM \texttt{Scene\_A/Train} & $\cdot$ & 4,392 frames & Joint A1/A2 cascade + signed band readout \\
\midrule
Track~A (Stills) & MSRS (361), LLVIP (500), M3FD (650), RoadSc.\ (221), TNO (226) & $\cdot$ & 1,958 pairs & Native-grid fidelity \& bit-exact bypass audit \\
Track~A (Video) & VT-MOT \texttt{TEST} (118 seq., 82,660f), RefRT \texttt{TEST} (31 seq., 48,815f) & 149 & 131,475 frames & Causal 8-frame chunk streaming (up to 1080p) \\
Track~B (Weather) & AWMM-100K unseen (1,721), compound (132), HDO stills (252) & $\cdot$ & 2,105 pairs & 14 single-weather, compound, and field cohorts \\
Track~C (OmniDeg) & 9 atmospheric, optical, illumination, and sensor corruptions & $\cdot$ & 216 conditions & 24 held-out clean pairs $\times$ 9 corruptions \\
Track~D (TempWorld) & Clean (18$\times$24f), blackout/flicker (24$\times$13f), 4-way, HDO/M3SVD & 27$^{\dagger}$ & 2,265 frames & Dropouts, AGC flicker, 4-way outage rollouts \\
Perception Suites & Degraded FMB (280$\times$5), M3FD (200$\times$4), VT-MOT 16f blackout & $\cdot^{\dagger}$ & 2,596 frames & Frozen SegFormer-B0 mIoU and YOLOX AP / MOTA \\
Track~E (Transfer) & Lytro (20), MFFW (13), MEFB (100), Harvard Brain (72) & $\cdot$ & 205 pairs & Frozen 2.54B encoder + task-conditioned heads \\
\midrule
\rowcolor{RowTint}
\textbf{Held-Out Total} & \textbf{Deduplicated test videos ($149{+}21\text{ HDO}{+}6\text{ M3SVD}$) \& frames} & \textbf{176} & \textbf{139,930} & \textbf{$>$2.35M cumulative full-resolution inferences} \\
\multicolumn{5}{@{}l}{\textit{$^{\dagger}$Track~D and outage clips sub-sample held-out M3SVD (6), HDO (21), RefRT, and VT-MOT test sequences without double-counting.}} \\
\bottomrule
\end{tabular}%
}
\end{scriptsize}
\end{center}
\end{table}

\paragraph{Checkpoint Integrity, Streaming Boundary Protocol, and Strict Source Isolation.}
Evaluation runners record SHA-256 checkpoint fingerprints and preserve each baseline sampling schedule (including the 100-step reverse SDE for ReCoFuse~\citep{zhang2026recofuse}) while removing method-specific padding prior to native-grid scoring. All splits enforce source-level isolation across both Stage~1 world adaptation and Stage~2 readout training via CRC, decoded pixel matching, SHA-256 frame hashing, and perceptual hashing (5,170 AWMM and 5,498 HDO alias rows are quarantined from Stage~1; ten overlapping training rows and the RefRT pair \texttt{2boys}/\texttt{couple} are excluded; and the 1,973 unseen Track~B weather pairs plus 132 official compound \texttt{Scene\_B} test pairs record zero overlap with training banks). During causal video streaming, each sequence initializes an empty memory cache ($\mathcal{H}_0{=}\emptyset$) with cross-modal bridge prior $\pi_0$, then processes consecutive non-overlapping 8-frame chunks (two temporal VAE blocks per step, padding any final partial tail to $4n{+}1$ and cropping back to native length) while rolling the $W{=}6$ clean-endpoint KV deque across chunk boundaries with zero future leakage. Spatial video fidelity is scored every eighth frame across all 149 sequences (16,494 scored frames), while temporal warping error $E_{\mathrm{warp}}$ and chunk-seam ratio $R_{\mathrm{seam}} = \langle\|y_t-y_{t-1}\|_1\rangle_{\mathcal{T}_{\mathrm{seam}}}/\langle\|y_t-y_{t-1}\|_1\rangle_{\mathcal{T}_{\mathrm{in}}}$ aggregate all 131,326 frame transitions across 8-frame chunk boundaries versus intra-chunk steps (${>}1$ amplifies seams, ${\approx}1$ matches normal motion, ${\le}1$ under AGC step jumps confirms zero seam spike), and future-perturbation checks verify $\max_t\|y_t(x_{>t})-y_t(x'_{>t})\|_\infty{=}0.0$.

\section{CN-BDF Optimality Proof, Architecture, and Training Objectives}
\label{app:details}

\subsection{Closed-Form Optimality of the CN-BDF Rational Phase Law}

Consider a zero-mean clean latent coordinate $s$ with prior variance $v>0$ and noisy sensor observation $y=s+\eta$, where the corruption $\eta$ has second moment $\delta\ge 0$ uncorrelated with $s$. Under variance-preserving noise bridge $u=\sqrt{1-x}\,y+\sqrt{x}\,\xi$ with $x\in[0,1]$ and independent standard Gaussian $\xi$, a local linear denoiser calibrated on clean data applies shrinkage coefficient $c(x)=\sqrt{1-x}\,v/D(x)$ with $D(x)=v+(1-v)x$. Summing the conditional clean-model variance $xv/D(x)$ and the attenuated observation-corruption variance yields the local mean-squared estimation risk:
\begin{equation}
  R(x) = \frac{v^2\delta(1-x)^2}{D(x)^2} + \frac{xv}{D(x)}.
  \label{eq:app-risk}
\end{equation}
Applying the identity $D(x)+(1-x)D'(x)=1$ differentiates \cref{eq:app-risk} cleanly with respect to noise level $x$:
\begin{equation}
  R'(x) = \frac{v^2}{D(x)^3}\bigl[D(x)-2\delta(1-x)\bigr].
  \label{eq:app-risk-grad}
\end{equation}
Because $D(x)>0$ on $[0,1]$, the sign of $R'(x)$ matches $1-(1+2\delta-v)(1-x)$. Whenever $2\delta\le v$, $R'(x)\ge 0$ across $[0,1]$, so the exact surrogate-risk minimizer sits at the boundary $x^{\star}=0$ (an analytical zero-phase dead zone where clean sensors bypass diffusion noise altogether). Whenever $2\delta>v$, $R'(x)$ vanishes uniquely in $(0,1)$ at $x^{\star}=(2\delta-v)/(1+2\delta-v)$. Defining excess corruption energy $e_t^m=\max(2\delta_t^m-v_t^m,0)$ yields the exact minimizer of the stated local Gaussian surrogate risk across both regimes:
\begin{equation}
  \phi_t^m = \frac{e_t^m}{1+e_t^m}.
  \label{eq:app-cnbdf-opt}
\end{equation}
At worst, $R(\phi_t^m)\le R(1)=v$, bounding surrogate estimation risk by the prior variance even under severe corruption. This closed-form law serves as a principled analytical schedule for our nonlinear 3D DiT rather than a global nonlinear optimality claim; both $\delta_t^m$ and $v_t^m$ are calibrated via ridge regression on shared normalized 48-channel Wan2.2-VAE latents so their scales match directly. Combining $1-\phi_t^m$ with availability $a_t^m\in\{0,1\}$ and floor $k_0$ gives $k_t^m=1-a_t^m(1-k_0)(1-\phi_t^m)$, bridging clean sensors ($k_t^m=k_0$) and blackouts ($k_t^m=1$).

\subsection{World State Construction, Physics-Ordered Cascade, and Hyperparameters}

Both modalities encode into 48-channel latents via the shared Wan2.2-VAE ($705.8$M frozen params: native $[-1,1]$ RGB plus rank-4 causal \texttt{Conv3d} LWIR encoder LoRA and calibrated latent affine normalization), where clean video blocks define Stage~1 target $s_t$. On the latent grid, a pre-calibrated causal 96-feature estimator (\texttt{GPUReliabilityNet}, $0.015$M frozen params: Hann 2D-FFT phase correlation, two-layer $8{\to}16{\to}16$ \texttt{SiLU} innovation stem, and seven quantiles $[0.01..0.99]$ under \texttt{LayerNorm}) predicts corruption energy $\delta_t^m$ via $\lambda{=}12$ ridge regression on $[1,z,|z|,z^2]$ and six sigmoid mechanism scores. At $t{=}0$, $\pi_0^m=a_0^{\bar{m}}\mathcal{B}(z_0^{\bar{m}})$ projects the companion sensor via ridge bridge $\mathcal{B}$ with $v_0^m=\bar{v}_{\mathrm{bridge}}^m+a_0^{\bar{m}}\delta_0^{\bar{m}}$; for $t{\ge}1$, $\pi_t^m=(1-0.35a_t^{\bar{m}})\hat{s}_{t-1}^m+0.35a_t^{\bar{m}}\mathcal{B}(z_t^{\bar{m}})$ with $v_t^m=0.025+0.25\|\hat{s}_{t-1}^m-\hat{s}_{t-2}^m\|_2^2$. At inference ($k_0{=}0$), $\hat{s}_t$ averages $K{=}8$ fixed-seed Gaussian trajectories and re-embeds at $k{=}0$ into the $W{=}6$ KV cache.

When active ($\rho_t^m{=}1$), restoration stage $j\in\{1,2\}$ predicts spatial trust $T_j^m=\sigma(-\ell_j^m)$ and bounded residual $d_j^m$ around physical center $c_j^m$ (using $(x_t^{\mathrm{vi}}+\hat{s}_t^{\mathrm{vi}})/2$ and $x_t^{\mathrm{ir}}$ in Stage~A1 for additive cleanup, and Stage~A1 outputs in Stage~A2 for scattering and exposure inversion):
\begin{equation}
  r_j^m = T_j^m r_{j-1}^m + (1-T_j^m)\operatorname{clip}_{[0,1]}\!\bigl(c_j^m + 1.15\tanh d_j^m\bigr).
  \label{eq:app-trust-stage}
\end{equation}
Inactive streams ($\rho_t^m{=}0$; $\beta$ inactive $<0.05$) route $r_2^m=x_t^m$ directly. Over $(r_2^{\mathrm{vi}},r_2^{\mathrm{ir}})$, reflect-padded Gaussian smoother $G$ with kernel $k=(1,4,6,4,1)^\top/16$ defines fine band $\mathcal{B}_1=I-G$ and structural band $\mathcal{B}_2=G-G^3$. Temperature-scaled sigmoid routing ($\tau_1{=}12$, $\tau_2{=}9$) of normalized Sobel and $7{\times}7$ standard-deviation contrasts mixes signed source bands into dominant detail $d_j$, entering base luminance $y^0$ within envelope $C_j=\max_m|\mathcal{B}_j r_2^m|+10^{-4}$ via gain $\gamma_j=1.15\,\sigma(g_j)\in(0,1.15)$ before gamut-safe YCbCr chroma fusion:
\begin{equation}
  \tilde{b}_j = \operatorname{clip}_{[-C_j,C_j]}\!\bigl(\mathcal{B}_j y^0 + \gamma_j(d_j-\mathcal{B}_j y^0)\bigr).
  \label{eq:app-band-clamp}
\end{equation}
For training supervision against clean visible luminance $u$ and thermal reference $v$ with Sobel operators $(S_x,S_y)$, gradient magnitude $G_a$, dominant envelope $M=\max(G_u,G_v)$, and soft dominance weights $(w,w_2)$, the fusion loss combines intensity-salience matching with four differentiable Petrovic-inspired edge terms~\citep{xydeas2000qabf}, starting with vector-gradient orientation alignment:
\begin{equation}
  \mathcal{L}_{\mathrm{vec}} = \sum_{a\in\{x,y\}}\bigl\langle|S_a f-w S_a u-(1-w)S_a v|\bigr\rangle.
  \label{eq:app-lvec}
\end{equation}
Dominant edge sharpness is supervised while penalizing synthetic gradient overshoot above source envelopes through positive-branch hinge regularization:
\begin{equation}
  \mathcal{L}_{\mathrm{over}} = \bigl\langle|G_f-M|\bigr\rangle + 1.58\,\bigl\langle\max(G_f-M-0.005, 0)\bigr\rangle.
  \label{eq:app-lover}
\end{equation}
Signed multiscale band alignment further locks fine and structural detail to the clearer modality across both Gaussian bands:
\begin{equation}
  \mathcal{L}_{\mathrm{band}} = 1.2\bigl\langle|\mathcal{B}_1 f-w\mathcal{B}_1 u-(1-w)\mathcal{B}_1 v|\bigr\rangle + 0.9\bigl\langle|\mathcal{B}_2 f-w_2\mathcal{B}_2 u-(1-w_2)\mathcal{B}_2 v|\bigr\rangle.
  \label{eq:app-lband}
\end{equation}
\cref{tab:app_hyperparameters} summarizes all architectural dimensions and optimization schedules for \textbf{OmniSpec-World}.

\begin{table}[!ht]
\caption{Architecture and optimization specification for \textbf{OmniSpec-World}.}
\label{tab:app_hyperparameters}
\begin{center}
\begin{scriptsize}
\setlength{\tabcolsep}{6.0pt}
\begin{tabular}{@{}lp{0.73\linewidth}@{}}
\toprule
Module / Stage & Configuration \& Training Schedule \\
\midrule
World Backbone & 2.541B unmerged DiT (2.522B merged): blocks $0..19$ of Wan2.2-TI2V~\citep{wan2025}, 48-ch Wan2.2-VAE (705.8M), $384{\times}512$, $W{=}6$, $K{=}8$, $k_0{=}0$ \\
World LoRA Adaptation & 22.59M trainable (19.01M rank-16 $q,k,v,o$/FFN LoRA + 3.59M CN-BDF AdaLN; 0.015M frozen \texttt{GPUReliabilityNet}), batch 256, 3,200 steps \\
Restoration Cascade & Two 4-scale U-Nets, $(48,96,192,256)$, depths $(2,2,3,4)$, 20/37 ch, 34-D FiLM ($[0{:}25]$ 5-ch stats, $[25{:}27]$ $\phi_{\max}$, $[27{:}33]$ mech, $[33]$ $\beta$; 9.484M) \\
Signed Band Readout & Base mixture + reflect-padded $5{\times}5$ Gaussian bands + three $3{\times}3$ signed routing convs ($57{\to}32{\to}32{\to}4$, +0.031M; total native readout 9.515M $\approx$ 9.52M) \\
Joint Readout Training & 4,392 source-isolated frames, batch 32 (10 full views + 22 $256{\times}256$ tiles), 2,400 AdamW steps, cosine decay, grad clip 1.0 \\
Learning Rates \& EMA & Dual-rate AdamW ($2.5{\times}10^{-5}$ restoration, $2.2{\times}10^{-4}$ readout, weight decay $10^{-4}$), 150-step warmup, EMA $0.992{\to}0.998$ \\
\bottomrule
\end{tabular}
\end{scriptsize}
\end{center}
\end{table}

\section{Extended Clean, Adverse-Weather, and Multi-Degradation Benchmarks}
\label{app:image_benchmarks}

\cref{tab:app_track_ab} details per-dataset clean image performance across all 1,958 Track~A pairs alongside representative Track~B weather and field cohorts~\citep{li2026awfusion,li2026amgfuse}. Here $\mathrm{PSNR}_{\max}{=}\max_m\mathrm{PSNR}(y,x_{\mathrm{clean}}^m)$ and $\mathrm{SSIM}_{\max}{=}\max_m\mathrm{SSIM}(y,x_{\mathrm{clean}}^m)$ measure fidelity to the clearer clean reference and are paired with complementary two-source structure, information, edge-transfer ($Q_{\mathrm{abf}}$), and artifact ($N_{\mathrm{abf}}$) metrics so single-modality copying cannot score high across the suite. On clean urban benchmarks, CN-BDF triggers per-modality zero-phase bypass on $96.7\%/98.3\%$ (MSRS), $90.0\%/88.3\%$ (LLVIP), and $95.0\%/91.7\%$ (M3FD) of VIS/IR streams (joint bypass $78.3\%$ to $95.0\%$), preserving bypassed tensors with $0.0$ maximum pixel difference. Across severe compound precipitation (\texttt{Test\_3}), real mountain fog, and field-captured HDO pairs, single-pass blind \textbf{OmniSpec-World} outperforms one-pass and two-pass specialist cascades by $+3.02$ to $+4.06$\,dB in $\mathrm{PSNR}_{\max}$ with low edge artifact rates.

\begin{table}[!ht]
\caption{Per-dataset Track~A clean fusion breakdown (left, 1,958 pairs) and representative Track~B adverse-weather and field cohorts against one-pass (1P) and two-pass (2P) weather specialists in $\mathrm{PSNR}_{\max}$ (right).}
\label{tab:app_track_ab}
\begin{center}
\begin{scriptsize}
\setlength{\tabcolsep}{3.6pt}
\begin{tabular}{@{}lrrrrr|lrrrrrrr@{}}
\toprule
\multicolumn{6}{c|}{\textbf{(a) Track A: Clean Datasets (OmniSpec-World)}} & \multicolumn{8}{c}{\textbf{(b) Track B: Weather \& Field Cohorts ($\mathrm{PSNR}_{\max}\uparrow$ vs.\ Specialists)}} \\
Metric & MSRS & LLVIP & M3FD & RoadSc. & TNO & Cohort ($n$) & \textbf{Ours} & SSIM$\uparrow$ & $Q_{\mathrm{abf}}\uparrow$ & $N_{\mathrm{abf}}\downarrow$ & AW-1P & AW-2P & AMG-1P \\
\midrule
Pairs ($n$) & 361 & 500 & 650 & 221 & 226 & Test\_3 Rain+Snow (44) & \textbf{28.39} & 0.6559 & 0.4768 & 0.2287 & \underline{25.37} & 24.29 & 22.97 \\
PSNR$_{\max}\uparrow$ & 43.45 & 27.19 & 29.53 & 23.35 & 32.33 & HDO Real Field (252) & \textbf{28.89} & 0.6727 & 0.5786 & 0.0865 & 21.90 & 22.94 & \underline{24.83} \\
SSIM$\uparrow$ & 0.7151 & 0.6779 & 0.6972 & 0.7078 & 0.7561 & Real Mountain Fog (23) & \textbf{26.55} & 0.8482 & 0.6279 & 0.1448 & 22.45 & 20.55 & \underline{23.18} \\
SSIM$_{\max}\uparrow$ & 0.9908 & 0.9132 & 0.9311 & 0.8730 & 0.9402 & Test\_1 Haze+Rain (44) & \textbf{20.75} & 0.5780 & 0.4593 & 0.2484 & 8.80 & \underline{20.38} & 15.85 \\
MS-SSIM$_{\max}\uparrow$ & 0.9966 & 0.9507 & 0.9587 & 0.9104 & 0.9419 & Snow Heavy (258) & \textbf{16.07} & 0.6032 & 0.3293 & 0.2117 & 14.08 & 13.87 & \underline{15.09} \\
VIF$\uparrow$ & 0.5204 & 0.4543 & 0.4024 & 0.3572 & 0.5284 & Snow Medium (258) & \textbf{15.45} & 0.6265 & 0.3392 & 0.1627 & 14.47 & 13.89 & \underline{15.40} \\
MI$\uparrow$ & 5.068 & 4.219 & 4.981 & 4.009 & 4.462 & Rain Light (258) & 17.77 & 0.7010 & 0.4547 & 0.1089 & \underline{18.66} & 17.54 & \textbf{21.53} \\
$Q_{\mathrm{abf}}\uparrow$ & 0.7038 & 0.6833 & 0.6611 & 0.5598 & 0.5319 & Haze Medium (50) & 15.91 & 0.6340 & 0.3705 & 0.1101 & \underline{20.08} & 17.22 & \textbf{22.46} \\
$N_{\mathrm{abf}}\downarrow$ & 0.0558 & 0.0528 & 0.0749 & 0.1452 & 0.2102 & \cellcolor{RowTint}\textbf{All-Weather Mean (2,105)} & \cellcolor{RowTint}\textbf{18.52} & \cellcolor{RowTint}\textbf{0.6529} & \cellcolor{RowTint}\textbf{0.4131} & \cellcolor{RowTint}\textbf{0.1469} & \cellcolor{RowTint}\underline{17.58} & \cellcolor{RowTint}17.10 & \cellcolor{RowTint}17.06 \\
Zero-Phase (\%) & 96.7 & 86.0 & 88.3 & 0.0 & 0.0 & \multicolumn{8}{l}{\textit{Note: All-Weather Mean weights all 14 cohorts across 2,105 pairs (\cref{tab:clean_weather}(b)).}} \\
\bottomrule
\end{tabular}
\end{scriptsize}
\end{center}
\end{table}

\begin{figure}[!ht]
\centering
\includegraphics[width=\linewidth]{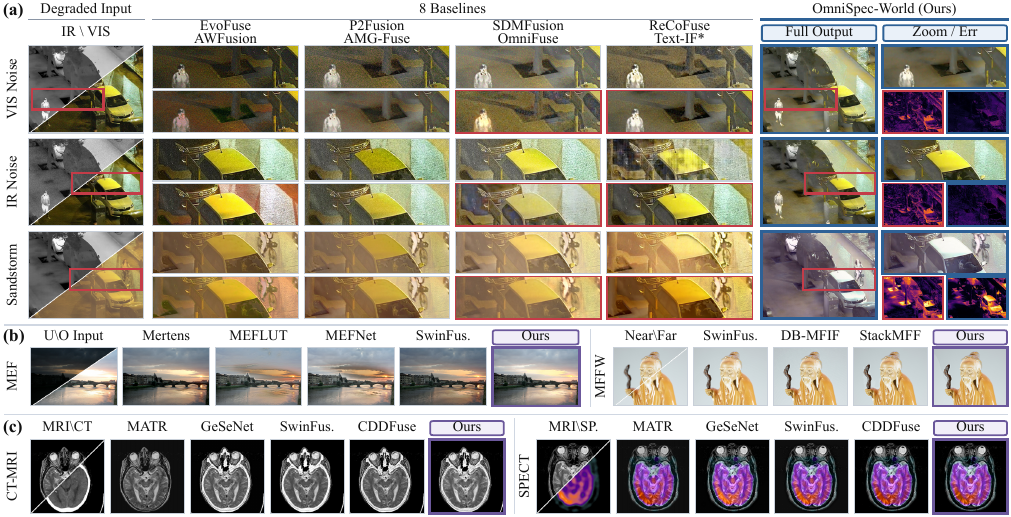}
\caption{Complementary qualitative comparisons matching \cref{fig:qualitative}. (a) Visible noise, thermal noise, and atmospheric sandstorm with $2{\times}4$ baseline zooms and pixel residual maps. (b) Six-method MEFB (\texttt{Arno}) and five-panel MFFW (\texttt{mffw\_04}). (c) Harvard CT-MRI and SPECT-MRI brain fusion.}
\label{fig:app_qual_ext}
\end{figure}

On \textbf{Track~C (OmniDeg-Bench)}, \cref{tab:app_track_c_ext} extends \cref{tab:omnideg} with ten complementary modality-specific structural and information metrics averaged across all 216 pairs, while \cref{tab:app_track_c_perdeg} breaks down \textbf{OmniSpec-World} across each of the nine corruptions. Blind \textbf{OmniSpec-World} ranks first among all blind methods on every metric and surpasses oracle-prompted Text-IF~\citep{yi2024textif} on nine of the ten complementary metrics (widening $\mathrm{SSIM}_{\max}$ from $0.6881$ to $0.8556$ and $\mathrm{MS\text{-}SSIM}_{\max}$ from $0.7914$ to $0.8947$). \cref{fig:app_qual_ext} provides complementary visual and residual error comparisons across visible noise, thermal noise, atmospheric sandstorm, multi-exposure, real multi-focus, and CT/SPECT-MRI medical fusion.

\begin{table}[!ht]
\caption{Extended complementary metrics on \textbf{Track~C (OmniDeg-Bench, 216 pairs)} complementing \cref{tab:omnideg}. \textbf{Bold} and \underline{underline} denote top and runner-up scores.}
\label{tab:app_track_c_ext}
\begin{center}
\begin{scriptsize}
\setlength{\tabcolsep}{2.9pt}
\begin{tabular}{@{}lc|cccccccccc@{}}
\toprule
Method & Blind & PSNR$_{\mathrm{vi}}\uparrow$ & SSIM$_{\mathrm{vi}}\uparrow$ & SSIM$_{\mathrm{ir}}\uparrow$ & SSIM$_{\max}\uparrow$ & MS-SSIM$\uparrow$ & MS-SSIM$_{\max}\uparrow$ & Src.\ Struct.$\uparrow$ & SCD$\uparrow$ & $Q_{\mathrm{NCIE}}\uparrow$ & $Q_{\mathrm{CV}}\downarrow$ \\
\midrule
EvoFuse~\citep{liu2026evofuse}       & Yes    & 16.01 & 0.5088 & 0.3650 & 0.5273 & 0.6237 & 0.7121 & 0.5054 & \underline{1.1187} & 0.8049 & 615.8 \\
SDMFusion~\citep{liu2026sdmfusion}   & Yes    & 11.76 & 0.4366 & 0.3731 & 0.5453 & 0.6091 & 0.7433 & 0.4638 & 0.9782 & 0.8057 & 700.5 \\
ReCoFuse~\citep{zhang2026recofuse}   & Yes    & 13.73 & 0.4939 & 0.4093 & 0.5901 & 0.5740 & 0.6781 & 0.5082 & 0.8780 & 0.8048 & 869.4 \\
TemCoCo~\citep{gong2025temcoco}      & Yes    & 16.65 & 0.5640 & 0.3749 & 0.5859 & 0.6222 & 0.7410 & 0.5423 & 0.9082 & 0.8058 & 654.1 \\
AWFusion~\citep{li2026awfusion}      & Yes    & 15.87 & 0.5050 & 0.3769 & 0.5536 & 0.6053 & 0.7176 & 0.5096 & 1.0477 & 0.8055 & 640.0 \\
AMG-Fuse~\citep{li2026amgfuse}       & Routed & 13.40 & 0.4703 & 0.4295 & 0.5793 & 0.6044 & 0.7373 & 0.5108 & 1.0740 & 0.8056 & 712.7 \\
P2Fusion~\citep{shi2026p2fusion}     & Yes    & 14.71 & 0.4601 & 0.4009 & 0.5527 & 0.5794 & 0.6960 & 0.4946 & 0.8798 & 0.8059 & 732.1 \\
OmniFuse~\citep{zhang2025omnifuse}   & Yes    & 14.73 & 0.5899 & \underline{0.4754} & \underline{0.6881} & 0.6308 & 0.7321 & 0.5772 & 0.8676 & 0.8059 & 636.5 \\
Text-IF~\citep{yi2024textif}         & Oracle & \textbf{17.42} & \underline{0.6121} & 0.4349 & 0.6772 & \underline{0.6485} & \underline{0.7914} & \underline{0.6092} & 1.0961 & \underline{0.8096} & \underline{544.4} \\
\midrule
\rowcolor{RowTint}
\textbf{OmniSpec-World (Ours)}       & \textbf{Yes} & \underline{16.87} & \textbf{0.7026} & \textbf{0.5651} & \textbf{0.8556} & \textbf{0.6936} & \textbf{0.8947} & \textbf{0.7094} & \textbf{1.1832} & \textbf{0.8118} & \textbf{506.6} \\
\bottomrule
\end{tabular}
\end{scriptsize}
\end{center}
\end{table}

\begin{figure}[!ht]
\centering
\includegraphics[width=\linewidth]{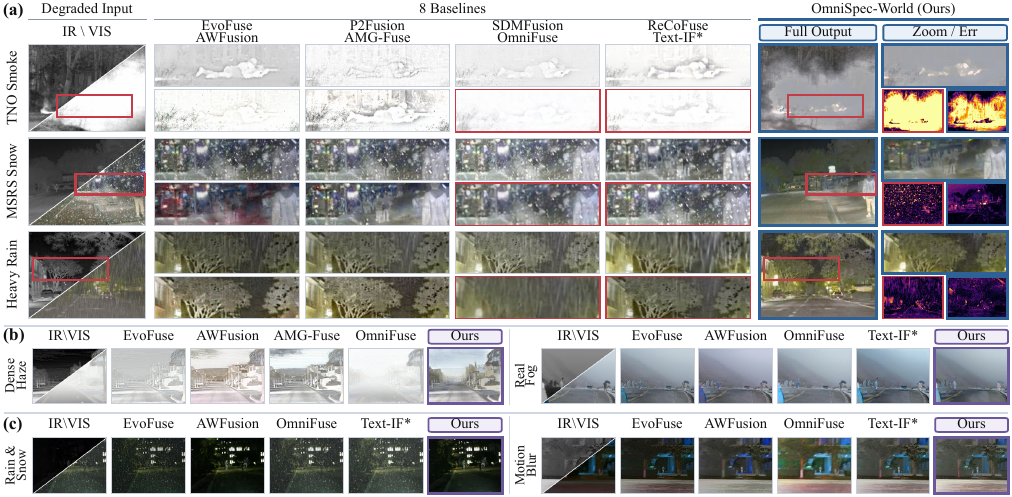}
\caption{Multi-dataset adverse-weather, tactical-smoke, and motion-blur comparisons across TNO, MSRS, AWMM-100K, and HDO. (a) Tactical smoke, heavy snow, and heavy rain pairing $2{\times}4$ baseline zooms with \textbf{OmniSpec-World} outputs and residual maps. (b) Dense road haze and real mountain fog. (c) Compound rain-snow and nighttime motion blur.}
\label{fig:app_weather_ext}
\end{figure}

Across individual degradation mechanisms in \cref{tab:app_track_c_perdeg}, asymmetric zero-phase routing keeps clean companion detail sharp under single-sensor noise, fixed-pattern stripes, and low thermal contrast ($\mathrm{SSIM}_{\max}\ge 0.8811$), while physics-ordered additive cleanup before scattering compensation preserves crisp geometry across lens raindrops, sandstorms, and joint dual-sensor noise. \cref{fig:app_qual_ext} illustrates sensor-level corruptions alongside multi-exposure, real multi-focus, and CT/SPECT-MRI medical comparisons, and \cref{fig:app_weather_ext} extends visual verification across TNO tactical smoke, MSRS heavy snow and compound precipitation, AWMM-100K heavy rain and whiteout road haze, HDO real mountain fog, and nighttime motion blur. Clearing localized snow and rain particles prior to global transmission recovery prevents scattering gain from amplifying foreground streaks, recovering obscured thermal targets and clean road geometry across diverse cameras and environments.

\begin{table}[!ht]
\caption{Per-degradation breakdown of \textbf{OmniSpec-World} across all nine corruptions of \textbf{Track~C (OmniDeg-Bench)} (24 pairs per row, scored against clean ground-truth source pairs).}
\label{tab:app_track_c_perdeg}
\begin{center}
\begin{scriptsize}
\setlength{\tabcolsep}{4.0pt}
\begin{tabular}{@{}l|ccccccccccc@{}}
\toprule
Degradation (24 Pairs) & PSNR$_{\max}\uparrow$ & SSIM$\uparrow$ & SSIM$_{\max}\uparrow$ & MS-SSIM$_{\max}\uparrow$ & VIF$\uparrow$ & MI$\uparrow$ & FMI$\uparrow$ & $Q_{\mathrm{abf}}\uparrow$ & $N_{\mathrm{abf}}\downarrow$ & $Q_{\mathrm{M}}\uparrow$ & $Q_{\mathrm{CV}}\downarrow$ \\
\midrule
Visible Sensor Noise & 29.88 & 0.6479 & 0.8947 & 0.9562 & 0.2975 & 3.863 & 0.4331 & 0.4583 & 0.0921 & 0.3687 & 471.8 \\
Infrared Sensor Noise & 28.22 & 0.6535 & 0.8879 & 0.9294 & 0.3522 & 4.400 & 0.7296 & 0.5961 & 0.1174 & 1.1205 & 430.1 \\
Infrared Fixed Stripes & 27.18 & 0.6560 & 0.8874 & 0.9097 & 0.3610 & 4.435 & 0.7631 & 0.6089 & 0.0966 & 1.1995 & 445.3 \\
Low Infrared Contrast & 23.86 & 0.6641 & 0.8811 & 0.9063 & 0.3917 & 4.659 & 0.8027 & 0.6243 & 0.0670 & 1.3214 & 415.6 \\
Joint VIS + IR Noise & 28.28 & 0.6078 & 0.8307 & 0.9133 & 0.1991 & 2.859 & 0.3595 & 0.3672 & 0.1674 & 0.2301 & 469.2 \\
Extreme Low Light & 23.56 & 0.6011 & 0.8044 & 0.8607 & 0.2283 & 3.167 & 0.3083 & 0.3066 & 0.1096 & 0.2966 & 552.1 \\
Overexposure Glare & 16.93 & 0.5802 & 0.7340 & 0.7348 & 0.2880 & 2.680 & 0.3554 & 0.3858 & 0.1376 & 0.3692 & 826.3 \\
Atmospheric Sandstorm & 24.18 & 0.6315 & 0.8779 & 0.9191 & 0.2987 & 3.048 & 0.4620 & 0.4930 & 0.1126 & 0.3532 & 485.7 \\
Lens Raindrops & 26.17 & 0.6622 & 0.9019 & 0.9225 & 0.3935 & 4.133 & 0.6459 & 0.6203 & 0.0645 & 0.9103 & 463.1 \\
\midrule
\rowcolor{RowTint}
\textbf{OmniDeg Mean (216)} & \textbf{25.36} & \textbf{0.6338} & \textbf{0.8556} & \textbf{0.8947} & \textbf{0.3122} & \textbf{3.694} & \textbf{0.5400} & \textbf{0.4956} & \textbf{0.1072} & \textbf{0.6855} & \textbf{506.6} \\
\bottomrule
\end{tabular}
\end{scriptsize}
\end{center}
\end{table}

\section{Downstream Perception Bounds and Compute Efficiency}
\label{app:perception_runtime}

\begin{figure}[!ht]
\centering
\includegraphics[width=\linewidth]{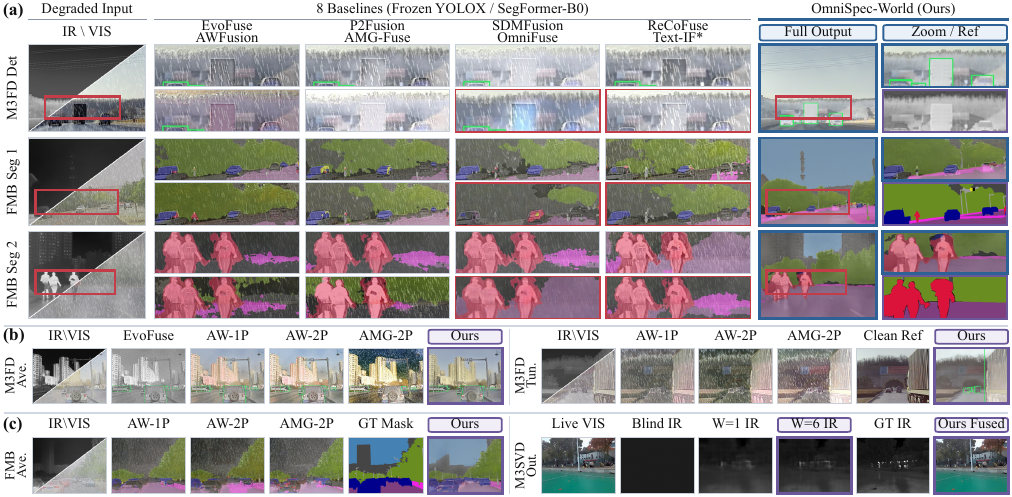}
\caption{Downstream perception and outage comparisons across M3FD, FMB, and M3SVD. (a) M3FD YOLOX detection and FMB SegFormer-B0 segmentation against eight baselines with reference crops. (b) M3FD avenue and tunnel rain-haze detection versus two-pass cascades. (c) FMB high-rise segmentation and M3SVD thermal blackout rollout ($t{=}18$).}
\label{fig:app_perception_qual}
\end{figure}

\cref{tab:app_wave_a2} reports per-corruption downstream perception across degraded FMB semantic segmentation (280 pairs $\times$ 5 corruptions, frozen Cityscapes SegFormer-B0~\citep{xie2021segformer}) and degraded M3FD object detection (200 pairs $\times$ 4 corruptions, frozen YOLOX~\citep{ge2021yolox}) under identical inference thresholds across all methods. Direct pixelwise blending propagates degraded-sensor noise into semantic backbones and depresses accuracy below single-modality Visible RGB, whereas \textbf{OmniSpec-World} lifts mean mIoU by $+8.45$ percentage points and mean AP@50 by $+0.0718$ over Visible RGB by suppressing weather interference within source band envelopes. \cref{fig:app_perception_qual} visualizes these downstream gains across M3FD highway and urban-night YOLOX detection, FMB daytime and nighttime SegFormer-B0 segmentation, two-pass weather specialist cascades, and M3SVD sixteen-frame blind thermal blackout rollouts.

\begin{table}[!ht]
\caption{Degraded FMB segmentation and M3FD detection against single-modality bounds and naive fusion baselines.}
\label{tab:app_wave_a2}
\begin{center}
\begin{scriptsize}
\setlength{\tabcolsep}{4.3pt}
\begin{tabular}{@{}l|cccccc|ccccc@{}}
\toprule
 & \multicolumn{6}{c|}{FMB Frozen SegFormer-B0 mIoU (\%, $\uparrow$)} & \multicolumn{5}{c}{M3FD Frozen YOLOX AP@50 ($\uparrow$)} \\
Method & Haze+Rain & VIS Noise & Low Light & Sandstorm & IR Stripe & \textbf{Mean} & Haze+Rain & VIS Noise & Low Light & Sandstorm & \textbf{Mean} \\
\midrule
Thermal IR & \underline{19.82} & 19.82 & 19.82 & 19.82 & 2.64 & 16.38 & \underline{0.2007} & 0.2007 & 0.2007 & 0.2007 & 0.2007 \\
Simple Avg & 18.87 & \underline{26.56} & \underline{20.58} & 20.84 & 13.66 & 20.10 & 0.1544 & 0.2622 & 0.1746 & 0.3058 & 0.2243 \\
Simple Max & 16.51 & 25.63 & 18.23 & \underline{21.85} & 23.28 & 21.10 & 0.1744 & 0.2481 & \underline{0.2033} & 0.3049 & \underline{0.2327} \\
Visible RGB & 14.68 & 24.96 & 14.07 & 21.31 & \textbf{40.62} & \underline{23.13} & 0.1513 & \textbf{0.3085} & 0.1001 & \textbf{0.3636} & 0.2309 \\
\midrule
\rowcolor{RowTint}
\textbf{OmniSpec-World (Ours)} & \textbf{33.21} & \textbf{31.78} & \textbf{24.38} & \textbf{34.20} & \underline{34.34} & \textbf{31.58} & \textbf{0.2844} & \underline{0.3053} & \textbf{0.2770} & \underline{0.3442} & \textbf{0.3027} \\
\bottomrule
\end{tabular}
\end{scriptsize}
\end{center}
\end{table}

\cref{tab:app_runtime} summarizes synchronized GPU latency, throughput, peak allocated VRAM, and practical hardware accessibility profiles across \textbf{OmniSpec-World} and representative external baselines, confirming streaming execution within consumer 12\,GB still-image and 16\,GB causal-video memory budgets.

\begin{table}[!ht]
\caption{Strict same-hardware GPU runtime, throughput, and isolated peak allocated VRAM at $480{\times}640$ resolution on one NVIDIA H100 (80\,GB) GPU (isolated subprocesses, identical software stack, 8 warmup + 25 CUDA-synchronized runs) alongside hardware budgets.}
\label{tab:app_runtime}
\begin{center}
\begin{scriptsize}
\resizebox{\textwidth}{!}{%
\setlength{\tabcolsep}{4.1pt}
\begin{tabular}{@{}lrrrr|lrrrr@{}}
\toprule
\multicolumn{5}{c|}{\textbf{(a) External Baselines (NVIDIA H100, $480{\times}640$, Official Interfaces)}} & \multicolumn{5}{c}{\textbf{(b) OmniSpec-World Modes (Same NVIDIA H100) \& Hardware Accessibility}} \\
Method (Mode) & Passes & Latency & FPS & VRAM & Inference / Reproduction Mode & Active DiT + Head$^{\ddagger}$ & Latency & FPS & VRAM \\
\midrule
EvoFuse & 1 & 8.4\,ms & 118.9 & 0.31\,GiB & \cellcolor{RowTint}\textbf{Isolated Readout} & \cellcolor{RowTint}9.52M & \cellcolor{RowTint}76.2\,ms & \cellcolor{RowTint}13.13 & \cellcolor{RowTint}0.95\,GiB \\
SDMFusion & 1 & 82.8\,ms & 12.1 & 5.11\,GiB & \cellcolor{RowTint}\textbf{Full Still (Clean Bypass)} & \cellcolor{RowTint}2.52B + 9.52M & \cellcolor{RowTint}266.1\,ms & \cellcolor{RowTint}3.76 & \cellcolor{RowTint}8.75\,GiB \\
TemCoCo & 1 & 189.6\,ms & 5.3 & 7.40\,GiB & \cellcolor{RowTint}\textbf{Full Still (Active Restore)} & \cellcolor{RowTint}2.52B + 9.52M & \cellcolor{RowTint}269.0\,ms & \cellcolor{RowTint}3.72 & \cellcolor{RowTint}8.75\,GiB \\
AWFusion (1P / 2P) & 1 / 2 & 278.2 / 556.4\,ms & 3.6 / 1.8 & 4.79\,GiB & \cellcolor{RowTint}\textbf{Causal Video (8-Frame Chunk)} & \cellcolor{RowTint}2.52B + 9.52M & \cellcolor{RowTint}165.1\,ms/f & \cellcolor{RowTint}6.06 & \cellcolor{RowTint}13.39\,GiB \\
P2Fusion & 1 & 303.5\,ms & 3.3 & 0.31\,GiB & \multicolumn{5}{l}{\textit{Still-image inference budget: $1{\times}12$\,GB consumer GPU ($8.75$\,GiB peak, \texttt{bf16})}} \\
AMG-Fuse (1P / 2P) & 1 / 2 & 336.2 / 672.5\,ms & 3.0 / 1.5 & 5.77\,GiB & \multicolumn{5}{l}{\textit{8-frame causal video budget: $1{\times}16$\,GB GPU ($13.39$\,GiB peak; H200 reaches $6.60$\,FPS)}} \\
VideoFusion (7f) & 1 & 343.7\,ms & 2.9 & 4.75\,GiB & \multicolumn{5}{l}{\textit{Training reproduction: $1{\times}24$\,GB GPU ($22.59$M LoRA + cached priors; $^{\ddagger}$LoRA folded into $2.52$B)}} \\
\bottomrule
\end{tabular}%
}
\end{scriptsize}
\end{center}
\end{table}

\section{2.54B Backbone-Depth and Memory Scaling Study}
\label{app:factorial}

\begin{figure}[!ht]
\centering
\includegraphics[width=\linewidth]{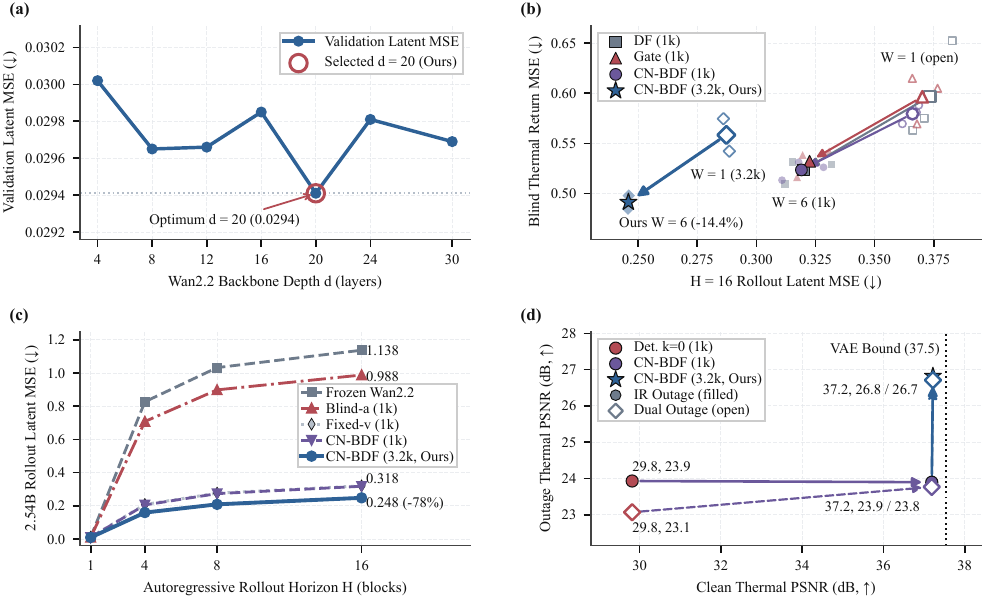}
\caption{2.54B world-model scaling and mechanism trajectories. (a) Seven-point Wan2.2 depth scaling ($d{=}20$). (b) Paired $W{=}1{\to}6$ vector-shift plane across 18 factorial and matched 3.2k runs. (c) Multi-horizon rollout curves ($H{\in}\{1,4,8,16\}$). (d) Decoded clean-versus-outage thermal fidelity plane.}
\label{fig:app_scaling_mechanisms}
\end{figure}

\cref{fig:app_scaling_mechanisms} and \cref{tab:app_factorial_summary} summarize our controlled depth and temporal-memory scaling study on the 2.54B Wan2.2-TI2V backbone. Sweeping transformer prefix depth $d\in\{4,8,12,16,20,24,30\}$ identifies $d{=}20$ as the optimal capacity-efficiency operating point ($0.0294$ validation latent MSE; \cref{fig:app_scaling_mechanisms}(a)), where 8-sample trajectory averaging ($K{=}8$) with CN-BDF lowers 5-seed latent error well below Diffusion Forcing and reliability-gate schedules. Across the 18-arm window-by-recipe factorial ($W\in\{1,6\}\times\{\text{CN-BDF},\text{Gate},\text{DF}\}\times\text{seeds }\{27,53,83\}$ at 1,000 updates), $W{=}6$ shifts every seed and recipe into lower rollout and blind-return error (\cref{fig:app_scaling_mechanisms}(b)), with CN-BDF winning 27 of 30 seed-level comparisons against Gate. Extending matched two-seed ($s_{27},s_{53}$) $W{=}1$ and $W{=}6$ CN-BDF training to 3,200 updates (\cref{tab:app_factorial_summary}(b)) confirms that six-block causal memory wins all 48 seed-window rollout pairs ($-14.42\%$ $H{=}16$ MSE) and 52 of 61 independent occlusion sequences ($+0.553$\,dB native ROI PSNR gain), demonstrating that multi-block clean-endpoint history stabilizes latent velocity and geometry across prolonged occlusions.

\begin{table}[!ht]
\caption{Three-seed 18-arm factorial summary at 1,000 updates (left, mean $\pm$ SD across seeds 27, 53, 83) and matched 3,200-step $W{=}6$ vs.\ $W{=}1$ paired bootstrap contrasts over 5,000 replicates (right).}
\label{tab:app_factorial_summary}
\begin{center}
\begin{scriptsize}
\setlength{\tabcolsep}{3.6pt}
\begin{tabular}{@{}clcccc|lcccc@{}}
\toprule
\multicolumn{6}{c|}{\textbf{(a) 18-Arm Factorial at 1,000 Steps (3-Seed Mean $\pm$ SD, $\downarrow$)}} & \multicolumn{5}{c}{\textbf{(b) Matched 3,200-Step $W{=}6$ vs.\ $W{=}1$ Contrasts}} \\
$W$ & Recipe & First MSE & H4 MSE & H8 MSE & H16 MSE & Metric (3,200 Steps) & $W{=}1$ & \textbf{$W{=}6$} & 95\% Bootstrap CI & Win Rate \\
\midrule
1 & DF & 0.0119 & 0.2320$\pm$.0024 & 0.3099$\pm$.0053 & 0.3733$\pm$.0087 & H4 Rollout MSE$\downarrow$ & 0.1782 & \textbf{0.1579} & $[+0.0186,+0.0219]$ & 48 / 48 \\
1 & Gate & 0.0107 & 0.2313$\pm$.0033 & 0.3090$\pm$.0059 & 0.3702$\pm$.0057 & H8 Rollout MSE$\downarrow$ & 0.2339 & \textbf{0.2067} & $[+0.0250,+0.0300]$ & 48 / 48 \\
1 & CN-BDF & 0.0099 & 0.2297$\pm$.0034 & 0.3065$\pm$.0052 & 0.3660$\pm$.0037 & H16 Rollout MSE$\downarrow$ & 0.2873 & \textbf{0.2459} & $[+0.0381,+0.0457]$ & 48 / 48 \\
6 & Gate & 0.0107 & 0.2105$\pm$.0040 & 0.2782$\pm$.0057 & 0.3225$\pm$.0073 & Blind Return MSE$\downarrow$ & 0.5584 & \textbf{0.4913} & $[+0.0498,+0.0845]$ & 52 / 61 \\
6 & DF & 0.0119 & \underline{0.2080$\pm$.0045} & \underline{0.2749$\pm$.0074} & \underline{0.3198$\pm$.0105} & Native ROI PSNR$\uparrow$ & 13.60\,dB & \textbf{14.16\,dB} & $[+0.266,+0.836]$\,dB & 46 / 61 \\
\midrule
\rowcolor{RowTint}
\textbf{6} & \textbf{CN-BDF} & \textbf{0.0098} & \textbf{0.2068$\pm$.0034} & \textbf{0.2741$\pm$.0061} & \textbf{0.3190$\pm$.0088} & CN-BDF vs.\ Gate ($W{=}6$) & \multicolumn{2}{c}{+0.0088 ROI gain} & $[+0.0026,+0.0162]$ & 15 / 15 \\
\multicolumn{11}{@{}l}{\textit{Note: Panel (b) pairs seeds $s_{27},s_{53}$ across $W{\in}\{1,6\}$ at 3,200 steps; the three-seed ($s_{27},s_{53},s_{83}$) $W{=}6$ H16 mean is $0.2482$ (\cref{tab:app_wave_d_b}(a)).}} \\
\bottomrule
\end{tabular}
\end{scriptsize}
\end{center}
\end{table}

\section{Cross-Task Specialist Benchmarks and Frozen World-Feature Transfer}
\label{app:crosstask}

\textbf{Track~E} transfers our signed band-bounded readout architecture across multi-focus (Lytro 20 pairs, MFFW 13 pairs), multi-exposure (MEFB 100 pairs~\citep{zhang2021mefb}), and medical brain fusion (Harvard Whole Brain Atlas 72 test pairs across CT-MRI, PET-MRI, and SPECT-MRI) by pairing our shared frozen 2.54B world encoder with lightweight task-conditioned readout heads. Multi-focus and multi-exposure readouts fit sharpness and well-exposedness routing on disjoint synthetic natural RGB images (zero-shot on Lytro, MFFW, and MEFB), and medical fusion fits on the official Harvard training split verified free of test duplicates. \cref{tab:app_mff_mef,tab:app_mif} show that \textbf{OmniSpec-World} leads five of six metrics on both Lytro and MFFW, sweeps all seven metrics on MEFB, and leads $Q_{\mathrm{abf}}$ and SCD across all three Harvard brain modalities (top-two on 17 of 18 metrics). Injecting cached frozen world-encoder energy and coherence maps on MEFB further cuts perceptual error $Q_{\mathrm{CV}}$ by $10.3\%$, confirming that scene-level structural priors suppress halo artifacts across exposure extremes.

\begin{table}[!ht]
\caption{Full multi-focus (Lytro, MFFW) and multi-exposure (MEFB) specialist comparisons alongside the controlled 550-step frozen world-encoder feature ablation on MEFB.}
\label{tab:app_mff_mef}
\begin{center}
\begin{scriptsize}
\setlength{\tabcolsep}{2.4pt}
\begin{tabular}{@{}l|cccccc|l|ccccccc@{}}
\toprule
\multicolumn{7}{c|}{\textbf{(a) Multi-Focus Specialists (Lytro 20 / MFFW 13)}} & \multicolumn{8}{c}{\textbf{(b) Multi-Exposure Specialists \& World-Feature Ablation (MEFB 100)}} \\
Method & MI$\uparrow$ & VIF$\uparrow$ & $Q_{\mathrm{abf}}\uparrow$ & $N_{\mathrm{abf}}\downarrow$ & SSIM$\uparrow$ & $Q_{\mathrm{Y}}\uparrow$ & Method / Setting & EN$\uparrow$ & SD$\uparrow$ & MI$\uparrow$ & VIF$\uparrow$ & $Q_{\mathrm{abf}}\uparrow$ & $N_{\mathrm{abf}}\downarrow$ & MEF-SSIM$\uparrow$ \\
\midrule
\multicolumn{7}{@{}l|}{\textit{Lytro (20 pairs)}} & Mertens & 7.090 & \underline{56.10} & 3.526 & \underline{1.476} & 0.7624 & \underline{0.0203} & 0.8569 \\
MFF-GAN & 4.205 & 1.099 & 0.6449 & 0.1784 & 0.8148 & 0.9450 & DPE-MEF & 7.282 & 55.84 & 3.054 & 1.241 & 0.6373 & 0.1984 & 0.8569 \\
SwinFusion & 4.574 & 1.169 & 0.7058 & 0.0227 & \textbf{0.8706} & 0.9669 & SwinFusion & 7.051 & 49.27 & \underline{3.601} & 1.383 & \underline{0.7685} & 0.0564 & 0.8913 \\
SESF & 5.738 & 1.359 & 0.7372 & 0.0265 & 0.8401 & 0.9826 & MEFLUT & 6.991 & 43.57 & 3.273 & 1.156 & 0.7213 & 0.0388 & 0.8992 \\
DB-MFIF & 5.522 & 1.355 & 0.7405 & 0.0730 & 0.8407 & 0.9837 & MEFNet & \underline{7.400} & 54.67 & 3.288 & 1.393 & 0.7356 & 0.1075 & \underline{0.9258} \\
DRPL & 5.681 & 1.360 & 0.7434 & 0.0675 & 0.8404 & \underline{0.9840} & \cellcolor{RowTint}\textbf{OmniSpec-World} & \cellcolor{RowTint}\textbf{7.444} & \cellcolor{RowTint}\textbf{61.04} & \cellcolor{RowTint}\textbf{3.879} & \cellcolor{RowTint}\textbf{1.557} & \cellcolor{RowTint}\textbf{0.7829} & \cellcolor{RowTint}\textbf{0.0132} & \cellcolor{RowTint}\textbf{0.9291} \\
\cmidrule{8-15}
StackMFF-V2 & \underline{6.175} & \underline{1.375} & \underline{0.7490} & \underline{0.0028} & 0.8405 & 0.9838 & \multicolumn{8}{c}{\textit{Controlled 550-Step Frozen World-Encoder Ablation on MEFB}} \\
\cellcolor{RowTint}\textbf{OmniSpec-World} & \cellcolor{RowTint}\textbf{6.194} & \cellcolor{RowTint}\textbf{1.382} & \cellcolor{RowTint}\textbf{0.7531} & \cellcolor{RowTint}\textbf{0.0012} & \cellcolor{RowTint}\underline{0.8408} & \cellcolor{RowTint}\textbf{0.9849} & Setting & SCD$\uparrow$ & MI$\uparrow$ & $Q_{\mathrm{CV}}\downarrow$ & $N_{\mathrm{abf}}\downarrow$ & VIF$\uparrow$ & SSIM$\uparrow$ & $\Delta Q_{\mathrm{CV}}$ \\
\cmidrule{1-7}\cmidrule{8-15}
\multicolumn{7}{@{}l|}{\textit{MFFW (13 pairs)}} & w/o World Feat. & 1.144 & 6.064 & 276.2 & 0.0442 & 0.7424 & 0.6162 & $\cdot$ \\
SwinFusion & 3.989 & 1.005 & 0.6681 & 0.0297 & \textbf{0.8535} & 0.9524 & \cellcolor{RowTint}\textbf{w/ World Feat.} & \cellcolor{RowTint}\textbf{1.266} & \cellcolor{RowTint}\textbf{6.139} & \cellcolor{RowTint}\textbf{247.7} & \cellcolor{RowTint}\textbf{0.0434} & \cellcolor{RowTint}\textbf{0.7435} & \cellcolor{RowTint}\textbf{0.6168} & \cellcolor{RowTint}\textbf{$-$10.3\%} \\
DB-MFIF & 4.294 & 1.121 & 0.6860 & 0.1137 & \underline{0.8205} & 0.9702 & \multicolumn{8}{l}{} \\
StackMFF-V2 & \underline{5.802} & \underline{1.246} & \underline{0.7265} & \underline{0.0068} & 0.8172 & \underline{0.9780} & \multicolumn{8}{l}{} \\
\cellcolor{RowTint}\textbf{OmniSpec-World} & \cellcolor{RowTint}\textbf{5.809} & \cellcolor{RowTint}\textbf{1.266} & \cellcolor{RowTint}\textbf{0.7281} & \cellcolor{RowTint}\textbf{0.0040} & \cellcolor{RowTint}0.8188 & \cellcolor{RowTint}\textbf{0.9816} & \multicolumn{8}{l}{} \\
\bottomrule
\end{tabular}
\end{scriptsize}
\end{center}
\end{table}

\begin{table}[!ht]
\caption{Full Harvard medical brain fusion specialist comparison across CT-MRI, PET-MRI, and SPECT-MRI (24 test pairs each).}
\label{tab:app_mif}
\begin{center}
\begin{scriptsize}
\setlength{\tabcolsep}{1.85pt}
\begin{tabular}{@{}l|cccccc|cccccc|cccccc@{}}
\toprule
 & \multicolumn{6}{c|}{CT-MRI (24 Pairs)} & \multicolumn{6}{c|}{PET-MRI (24 Pairs)} & \multicolumn{6}{c}{SPECT-MRI (24 Pairs)} \\
Method & MI$\uparrow$ & VIF$\uparrow$ & $Q_{\mathrm{abf}}\uparrow$ & $N_{\mathrm{abf}}\downarrow$ & SSIM$\uparrow$ & SCD$\uparrow$ & MI$\uparrow$ & VIF$\uparrow$ & $Q_{\mathrm{abf}}\uparrow$ & $N_{\mathrm{abf}}\downarrow$ & SSIM$\uparrow$ & SCD$\uparrow$ & MI$\uparrow$ & VIF$\uparrow$ & $Q_{\mathrm{abf}}\uparrow$ & $N_{\mathrm{abf}}\downarrow$ & SSIM$\uparrow$ & SCD$\uparrow$ \\
\midrule
MATR & \textbf{2.803} & \textbf{0.762} & 0.5291 & \textbf{0.0183} & 0.2801 & -0.174 & 2.488 & 0.681 & 0.7089 & \textbf{0.0059} & 0.3493 & 0.184 & 2.790 & 0.747 & 0.7094 & \underline{0.0223} & 0.3199 & 0.007 \\
GeSeNet & 2.080 & 0.508 & \underline{0.6290} & 0.0778 & 0.4792 & \underline{1.466} & 2.176 & 0.665 & 0.7311 & 0.0509 & 0.4843 & 1.275 & 2.305 & 0.666 & 0.7217 & 0.0836 & 0.4756 & \underline{1.441} \\
SwinFusion & 2.161 & 0.561 & 0.5771 & 0.0576 & \textbf{0.7517} & 1.532 & 2.414 & \underline{0.761} & \underline{0.7479} & 0.0432 & 0.3682 & 1.269 & 2.439 & 0.769 & 0.7371 & 0.0547 & 0.3410 & 0.599 \\
CDDFuse & 2.153 & 0.526 & 0.6145 & 0.0841 & \underline{0.7387} & 1.464 & \underline{2.542} & 0.749 & 0.7229 & 0.0606 & \textbf{0.7087} & \underline{1.483} & \textbf{3.062} & \underline{0.908} & \underline{0.7523} & 0.0744 & \underline{0.7127} & 1.051 \\
\midrule
\rowcolor{RowTint}
\textbf{OmniSpec-World} & \underline{2.355} & \underline{0.710} & \textbf{0.6723} & \underline{0.0233} & 0.7257 & \textbf{1.533} & \textbf{3.062} & \textbf{0.949} & \textbf{0.7865} & \underline{0.0122} & \underline{0.6996} & \textbf{1.656} & \underline{2.828} & \textbf{0.956} & \textbf{0.7643} & \textbf{0.0150} & \textbf{0.7255} & \textbf{1.706} \\
\bottomrule
\end{tabular}
\end{scriptsize}
\end{center}
\end{table}

\section{World-Model Mechanism Controls, Full 149-Video Audit, and Counterfactuals}
\label{app:oral_verification}

\paragraph{2.54B Mechanism Controls, Calibration, and Matched Readout Ablations.}
\cref{tab:app_wave_d_b} pairs our 2.54B world-backbone interventions (Wave~D latent rollouts on 24 validation windows and 61 occlusion sequences; Wave~D4 decoded native pixel thermal fidelity on 12 unseen 33-frame videos against the $37.54$\,dB VAE ceiling) with our six matched 3,200-step single-stage from-scratch readout ablations (Wave~B). Adapting frozen Wan2.2 via CN-BDF reduces 16-step rollout MSE by $78.2\%$ across three seeds ($1.1375\to 0.2482$). Withholding availability conditioning (\emph{Blind-$a$}) drives rollout error back near the unadapted backbone, fixing prior uncertainty (\emph{Fixed-$v$}) inflates clean-observation latent MSE $13.8{\times}$, and deterministic $k_0{=}0$ regression loses $7.40$\,dB on clean thermal observations while trailing CN-BDF across single-sensor and dual-sensor blackouts. Across matched 3,200-step static readout ablations, full \textbf{OmniSpec-World} attains top degraded FMB segmentation ($30.02\%$, gaining $+1.84$ percentage points over \emph{w/o World Prior} under extreme low light), and disabling the two-stage cascade or joint band head and gradient loss reduces mean mIoU by $0.72$ and $1.50$ percentage points. Across 516 disjoint clean and OmniDeg-Bench pairs, CN-BDF phase estimation achieves $0.9813$ IR AUROC and $0.8562$ VIS AUROC, exact peak-phase monotonicity ($\rho_{\max}{=}1.000$ across all five severity sweeps) with $0.000$ companion bleed, SHA-256 bit-identity across all $60/60$ bypassed clean pairs, and $26.8\%$ to $34.7\%$ lower empirical Sobel overshoot across degraded and clean scenes.

\begin{table}[!ht]
\caption{2.54B world-model mechanism controls and decoded pixel audit (left, Wave~D \& D4) alongside matched 3,200-step from-scratch readout ablations (right, Wave~B).}
\label{tab:app_wave_d_b}
\begin{center}
\begin{scriptsize}
\setlength{\tabcolsep}{2.4pt}
\begin{tabular}{@{}lrrrrrr|lrrrr@{}}
\toprule
\multicolumn{7}{c|}{\textbf{(a) 2.54B World Backbone Controls ($W{=}6$, Wave D \& D4)}} & \multicolumn{5}{c}{\textbf{(b) Matched 3.2k-Step Readout Ablations (Wave B)}} \\
Arm (Steps) & H4$\downarrow$ & H16$\downarrow$ & Obs.\ MSE$\downarrow$ & Occ.$\downarrow$ & Clean IR$\uparrow$ & IR / Dual Out.$\uparrow$ & Readout Variant & OmniDeg $Q_{\mathrm{abf}}\uparrow$ & $N_{\mathrm{abf}}\downarrow$ & Weather$\uparrow$ & FMB mIoU$\uparrow$ \\
\midrule
Frozen Wan2.2 (0) & 0.8269 & 1.1375 & $2.3{\times}10^{-5}$ & 0.9552 & $\cdot$ & $\cdot$ & w/o Band + Loss & 0.4126 & 0.1277 & \textbf{19.41} & 28.52\% \\
CN-BDF Blind-$a$ (1k) & 0.7080 & 0.9881 & $1.2{\times}10^{-5}$ & 0.8728 & $\cdot$ & $\cdot$ & w/o 2-Stage Cascade & 0.4833 & 0.1314 & 17.88 & 29.30\% \\
CN-BDF Fixed-$v$ (1k) & 0.2082 & 0.3205 & $1.5{\times}10^{-4}$ & 0.5287 & $\cdot$ & $\cdot$ & w/o Zero-Phase Gate & \textbf{0.4975} & \textbf{0.1243} & \underline{18.56} & 29.67\% \\
Det.\ $k_0{=}0$ (1k) & \textbf{0.1548} & \textbf{0.2069} & $1.4{\times}10^{-2}$ & \underline{0.5075} & 29.82 & 23.93 / 23.07 & w/o Asym.\ Bypass & \underline{0.4966} & \underline{0.1276} & 18.38 & 29.73\% \\
CN-BDF (1k, s27) & 0.2054 & 0.3179 & \underline{$1.1{\times}10^{-5}$} & 0.5311 & \underline{37.19} & 23.90 / \underline{23.77} & w/o World Prior & 0.4960 & 0.1297 & 18.04 & \underline{29.75\%} \\
\midrule
\rowcolor{RowTint}
\textbf{CN-BDF (3.2k, 3s)} & \underline{0.1594} & \underline{0.2482} & $\mathbf{1.0{\times}10^{-5}}$ & \textbf{0.4932} & \textbf{37.22} & \textbf{26.82 / 26.71} & \textbf{Full Matched (Ours)} & 0.4936 & 0.1290 & 17.88 & \textbf{30.02\%} \\
\multicolumn{12}{@{}l}{\textit{Note: Panel (b) trains all six arms from scratch for 3,200 single-stage steps; two-stage EMA readout reaches $31.58\%$ FMB mIoU (\cref{tab:mechanism_crosstask}(a)).}} \\
\bottomrule
\end{tabular}
\end{scriptsize}
\end{center}
\end{table}

\begin{figure}[!ht]
\centering
\includegraphics[width=\linewidth]{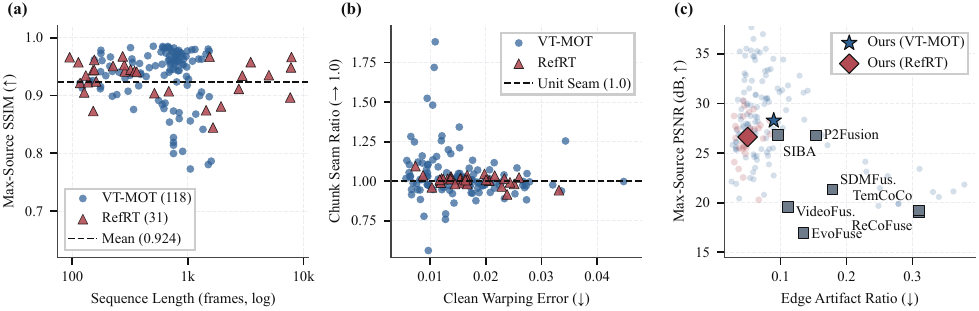}
\caption{Complete 149-video sole-checkpoint distribution across RefRT (31 sequences, 48,815 frames) and VT-MOT (118 sequences, 82,660 frames). (a) Sequence length versus max-source SSIM. (b) Clean warping error $E_{\mathrm{warp}}$ versus chunk-boundary seam ratio $R_{\mathrm{seam}}$. (c) Max-source PSNR versus edge artifact ratio $N_{\mathrm{abf}}$ against full-coverage external baselines.}
\label{fig:app_149video_distribution}
\end{figure}

\paragraph{Full 149-Video Sole-Checkpoint Audit.}
\cref{fig:app_149video_distribution} and \cref{tab:app_wave_c} report our complete sole-checkpoint evaluation across all 31 RefRT sequences (48,815 frames) and all 118 VT-MOT sequences (82,660 frames), totaling 131,475 native frames and 826,256 VT-MOT ground-truth tracking boxes across full multi-thousand-frame urban surveillance and drone clips (where frozen YOLOX + IoU \texttt{IdentityTracker} on \textbf{OmniSpec-World} outputs attains $0.3067$ IDF1 and $0.2076$ MOTA across all dense and distant crowd boxes with near-unit chunk seam ratios $R_{\mathrm{seam}}$).

\begin{table}[!ht]
\caption{Sole-checkpoint 149-video summary across all registered RefRT and VT-MOT sequences (131,475 native frames; $R_{\mathrm{seam}}{\approx}1$ confirms chunk boundaries match normal intra-chunk motion).}
\label{tab:app_wave_c}
\begin{center}
\begin{scriptsize}
\setlength{\tabcolsep}{5.2pt}
\begin{tabular}{@{}lrrrrrrrrrr@{}}
\toprule
Benchmark & Seq. & Native Frames & PSNR$_{\max}\uparrow$ & SSIM$\uparrow$ & SSIM$_{\max}\uparrow$ & MS-SSIM$_{\max}\uparrow$ & $Q_{\mathrm{abf}}\uparrow$ & $N_{\mathrm{abf}}\downarrow$ & $E_{\mathrm{warp}}\downarrow$ & $R_{\mathrm{seam}}$ \\
\midrule
\rowcolor{RowTint}
\textbf{RefRT (Full Suite)} & 31 & 48,815 & \textbf{26.63} & \textbf{0.7423} & \textbf{0.9298} & \textbf{0.9543} & \textbf{0.6860} & \textbf{0.0501} & \textbf{0.01705} & \textbf{1.0068} \\
\rowcolor{RowTint}
\textbf{VT-MOT (Full Suite)} & 118 & 82,660 & \textbf{28.28} & \textbf{0.6921} & \textbf{0.9224} & \textbf{0.9458} & \textbf{0.6448} & \textbf{0.0897} & \textbf{0.01552} & \textbf{1.0364} \\
\bottomrule
\end{tabular}
\end{scriptsize}
\end{center}
\end{table}

\begin{figure}[!ht]
\centering
\includegraphics[width=\linewidth]{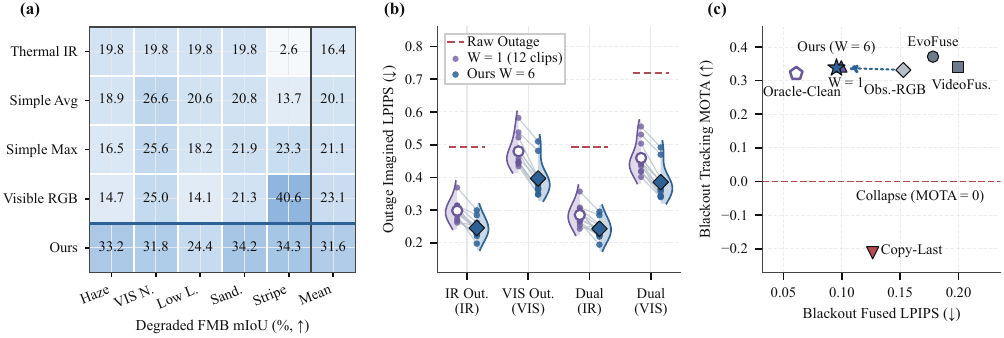}
\caption{Downstream perception synergy and outage tracking evaluation. (a) Annotated degraded FMB segmentation matrix across five corruptions. (b) Paired 12-video half-violin LPIPS distributions across four-way outages ($W{=}1{\to}6$). (c) Downstream VT-MOT thermal-blackout tracking MOTA versus fused LPIPS Pareto plane.}
\label{fig:app_perception_closedloop}
\end{figure}

\paragraph{Modality-Outage Predictions, World-State Necessity, and Downstream Outage Tracking.}
\cref{fig:app_perception_closedloop} and \cref{tab:app_wave_e} evaluate missing-modality predictions (learned cross-modal and temporal visual estimates rather than calibrated radiometric temperature measurements) under simulated flat-shutter blackouts across blind thermal horizons $L\in\{4,8,16,20\}$ ($W{=}6$ expanding its lead over $W{=}1$ from $+0.61$ to $+1.55$\,dB), four-way modality outages on 12 unseen 33-frame videos ($-17.7\%$ IR LPIPS and $-17.3\%$ VIS LPIPS vs.\ $W{=}1$), and downstream VT-MOT tracking across 16-frame blackouts on 12 object-dense sequences (1,780 ground-truth boxes during $t{=}9..24$, warmed on clean frames $t{=}0..8$ under identical frozen YOLOX thresholds). Under thermal blackout, static frame freezing collapses to $\mathrm{MOTA}{=}-0.2118$, whereas \textbf{OmniSpec-World} sustains $\mathrm{MOTA}{=}+0.3382$ matching the oracle-clean stream while cutting fused perceptual distortion LPIPS nearly in half relative to EvoFuse and VideoFusion.

\begin{table}[!ht]
\caption{Four-way counterfactual sensor outages on 12 unseen 33-frame videos (left) and real-annotation VT-MOT 16-frame thermal blackout tracking across 1,780 ground-truth boxes (right).}
\label{tab:app_wave_e}
\begin{center}
\begin{scriptsize}
\setlength{\tabcolsep}{3.3pt}
\begin{tabular}{@{}lrrrr|lrrrrrr@{}}
\toprule
\multicolumn{5}{c|}{\textbf{(a) Counterfactual World Rollouts (12 Clips)}} & \multicolumn{7}{c}{\textbf{(b) VT-MOT 16-Frame IR Blackout Tracking (1,780 GT Boxes)}} \\
Outage / Model & IR PSNR$\uparrow$ & IR LPIPS$\downarrow$ & VIS PSNR$\uparrow$ & VIS LPIPS$\downarrow$ & Method & Recall$\uparrow$ & F1$\uparrow$ & MOTA$\uparrow$ & IDF1$\uparrow$ & PSNR$_{\max}\uparrow$ & LPIPS$\downarrow$ \\
\midrule
IR Out.\ Observed & 11.67 & 0.4924 & 100.00 & 0.0000 & Oracle-Clean & 0.6624 & 0.6682 & +0.3213 & 0.6387 & $\cdot$ & 0.0609 \\
IR Out.\ $W{=}1$ & 25.11 & 0.2984 & 23.00 & 0.1088 & Copy-Last Fused & 0.3674 & 0.3780 & $-$0.2118 & 0.3676 & $\cdot$ & \underline{0.1264} \\
\cellcolor{RowTint}\textbf{IR Out.\ $W{=}6$} & \cellcolor{RowTint}\textbf{26.82} & \cellcolor{RowTint}\textbf{0.2457} & \cellcolor{RowTint}\textbf{23.10} & \cellcolor{RowTint}\textbf{0.1070} & Observed-RGB & 0.6713 & 0.6751 & +0.3320 & 0.6429 & $\cdot$ & 0.1527 \\
VIS Out.\ Observed & 100.00 & 0.0000 & 6.37 & 0.7195 & VideoFusion (Causal 7f) & 0.5944 & 0.6461 & \underline{+0.3393} & 0.6327 & \underline{17.26} & 0.1995 \\
VIS Out.\ $W{=}1$ & 37.54 & 0.0615 & 16.82 & 0.4797 & EvoFuse & \underline{0.6758} & \textbf{0.6898} & \textbf{+0.3713} & \textbf{0.6525} & 13.75 & 0.1781 \\
\cellcolor{RowTint}\textbf{VIS Out.\ $W{=}6$} & \cellcolor{RowTint}\textbf{37.54} & \cellcolor{RowTint}\textbf{0.0615} & \cellcolor{RowTint}\textbf{17.72} & \cellcolor{RowTint}\textbf{0.3969} & \cellcolor{RowTint}\textbf{OmniSpec-World ($W{=}6$)} & \cellcolor{RowTint}\textbf{0.6764} & \cellcolor{RowTint}\underline{0.6787} & \cellcolor{RowTint}+0.3382 & \cellcolor{RowTint}\underline{0.6471} & \cellcolor{RowTint}\textbf{23.33} & \cellcolor{RowTint}\textbf{0.0954} \\
Dual Out.\ $W{=}1$ & 25.27 & 0.2854 & 17.01 & 0.4595 & \multicolumn{7}{l}{} \\
\cellcolor{RowTint}\textbf{Dual Out.\ $W{=}6$} & \cellcolor{RowTint}\textbf{26.71} & \cellcolor{RowTint}\textbf{0.2432} & \cellcolor{RowTint}\textbf{17.80} & \cellcolor{RowTint}\textbf{0.3857} & \multicolumn{7}{l}{} \\
\bottomrule
\end{tabular}
\end{scriptsize}
\end{center}
\end{table}

To directly verify end-to-end necessity of the 2.54B causal world state on final fused video frames and downstream tracking when live sensor evidence disappears, \cref{tab:app_wave_f1} compares matched 3,200-step single-stage readouts with and without the world prior (\emph{Full-Matched + $W{=}6$} vs.\ \emph{No-World-Prior}), controlled 2.54B world backbones, and external baselines across 16-frame thermal, visible, and dual-sensor blackouts. Streaming blackouts expose a $+5.00$\,dB mean $\mathrm{PSNR}_{\max}$ gap between \emph{Full-Matched + $W{=}6$} and \emph{No-World-Prior} ($19.40$ vs.\ $14.40$\,dB, cutting LPIPS by $28.6\%$ to $44.7\%$) because persistent latent memory supplies the missing scene geometry when current observations vanish. Under total 16-frame dual-camera blackouts, \emph{No-World-Prior} and framewise \emph{EvoFuse} collapse to zero MOTA and \emph{Copy-Last} falls to $-0.2107$, whereas \textbf{OmniSpec-World ($W{=}6$)} achieves top final fused fidelity and lowest perceptual distortion across all three outage regimes ($19.85$\,dB mean $\mathrm{PSNR}_{\max}$) while sustaining positive object tracking from causal latent memory.

\begin{table}[!ht]
\caption{End-to-end world-state necessity on final fused video fidelity (12 unseen 33-frame sequences, 16-frame blackout window $t{=}9..24$) and downstream VT-MOT dual-outage tracking (1,780 GT boxes) across matched 3.2k ablations, 2.54B world controls, and external baselines.}
\label{tab:app_wave_f1}
\begin{center}
\begin{scriptsize}
\setlength{\tabcolsep}{3.4pt}
\begin{tabular}{@{}l|cc|cc|cc|c|cc@{}}
\toprule
 & \multicolumn{2}{c|}{IR Blackout (16f)} & \multicolumn{2}{c|}{VIS Blackout (16f)} & \multicolumn{2}{c|}{Dual Blackout (16f)} & 3-Outage & \multicolumn{2}{c}{Dual-Outage VT-MOT} \\
Method / World Configuration & PSNR$_{\max}\uparrow$ & LPIPS$\downarrow$ & PSNR$_{\max}\uparrow$ & LPIPS$\downarrow$ & PSNR$_{\max}\uparrow$ & LPIPS$\downarrow$ & Mean dB$\uparrow$ & MOTA$\uparrow$ & IDF1$\uparrow$ \\
\midrule
EvoFuse~\citep{liu2026evofuse} & 14.63 & 0.1555 & 7.83 & 0.4755 & 6.80 & 0.6752 & 9.75 & +0.0000 & 0.0000 \\
VideoFusion (Causal 7f)~\citep{tang2026videofusion} & 17.48 & 0.1687 & 8.30 & 0.5265 & 5.87 & 0.7272 & 10.55 & \textbf{+0.0320} & \underline{0.0917} \\
Copy-Last Fused ($t{=}8$ Freeze) & $\cdot$ & $\cdot$ & $\cdot$ & $\cdot$ & $\cdot$ & $\cdot$ & $\cdot$ & $-$0.2107 & \textbf{0.3682}$^{\dagger}$ \\
\midrule
No-World-Prior (Matched 3.2k) & 18.79 & 0.1241 & 12.72 & 0.5147 & 11.68 & 0.6608 & 14.40 & +0.0000 & 0.0000 \\
Frozen Wan2.2 (0k) + Readout & 20.61 & 0.1161 & 10.94 & 0.5836 & 11.36 & 0.5641 & 14.30 & +0.0034 & 0.0242 \\
No-Reliability (Blind-$a$, 1k) + Readout & 20.76 & 0.1054 & 11.29 & 0.4853 & 11.48 & 0.6248 & 14.51 & +0.0197 & 0.0603 \\
Short-Memory ($W{=}1$, 3.2k) + Readout & 23.00 & 0.0906 & 16.70 & 0.3546 & \underline{17.81} & 0.4110 & 19.17 & +0.0275 & 0.0857 \\
\rowcolor{RowTint}
\textbf{Full-Matched + $W{=}6$ World (3.2k)} & \underline{23.50} & \underline{0.0886} & \textbf{17.45} & \underline{0.3249} & 17.24 & \underline{0.3653} & \underline{19.40} & \textbf{+0.0320} & 0.0964 \\
\rowcolor{RowTint}
\textbf{OmniSpec-World ($W{=}6$, Ours)} & \textbf{23.70} & \textbf{0.0862} & \underline{17.43} & \textbf{0.3097} & \textbf{18.41} & \textbf{0.3453} & \textbf{19.85} & \underline{+0.0292} & 0.0894 \\
\multicolumn{10}{@{}l}{\textit{$^{\dagger}$Frame freezing triggers moving-actor false positives ($\mathrm{MOTA}{=}-0.2107$). Full-Matched trains 3.2k single-stage steps; Ours uses final two-stage EMA.}} \\
\bottomrule
\end{tabular}
\end{scriptsize}
\end{center}
\end{table}